\documentclass[10pt,conference,letterpaper]{IEEEtran}
\usepackage[T1]{fontenc}
\usepackage{amsmath}
\usepackage{newtxtext}
\usepackage[varvw]{newtxmath}
\usepackage{bm,graphicx,booktabs,multirow,xcolor,siunitx}
\usepackage[tracking=false]{microtype}
\usepackage{tikz,pgfplots,subcaption,algorithm,algpseudocode,enumitem,tabularx,balance,placeins}
\pgfplotsset{compat=1.16}
\usetikzlibrary{arrows.meta,positioning,calc,fit,backgrounds,shapes.geometric,shapes.misc,decorations.pathreplacing,matrix}
\usepackage[numbers,sort&compress]{natbib}
\usepackage[colorlinks,allcolors=linkblue]{hyperref}
\usepackage[capitalize]{cleveref}
\usepackage{xspace}
\newcommand{\sys}{OGAM-SLAM\xspace}
\newcommand{\paperauthors}{Tolga~Demirdal\textsuperscript{1,4}, Bora~G{\"u}ne{\c{s}}\textsuperscript{1,2}, Arda~Aln{\i}ak\textsuperscript{1,2}, Af{\c{s}}ar~Saranl{\i}\textsuperscript{1,2},\\M.~Mert~Ankaral{\i}\textsuperscript{1,2}, Sinan~Kalkan\textsuperscript{1,3}, A.~Ayd{\i}n~Alatan\textsuperscript{1,2}}
\newcommand{\paperaffiliation}{\textsuperscript{1}Center for Image Analysis (OGAM), \textsuperscript{2}Dept.\ of Electrical and Electronics Engineering, \textsuperscript{3}Dept.\ of Computer Engineering\\Middle East Technical University (METU), Ankara, T{\"u}rkiye\\\textsuperscript{4}TUM School of Computation, Information and Technology, Technical University of Munich, Germany}
\newcommand{\best}[1]{\textbf{#1}}
\newcommand{\second}[1]{\underline{#1}}
\newcommand{\fail}{$\times$}
\newcommand{\SE}{\mathrm{SE}(3)}
\newcommand{\Sim}{\mathrm{Sim}(3)}
\newcommand{\T}{\mathbf{T}}
\newcommand{\R}{\mathbf{R}}
\newcommand{\tr}{\mathbf{t}}
\newcommand{\pat}{\mathbf{p}}
\newcommand{\idepth}{d}
\newcommand{\flow}{\bm{\delta}}
\newcommand{\conf}{\bm{\Sigma}}
\newcommand{\hid}{\mathbf{h}}
\newcommand{\s}{s}
\newcommand{\etal}{et al.\xspace}
\definecolor{linkblue}{HTML}{1F4E8C}
\definecolor{cOurs}{HTML}{1F5FBF}
\definecolor{cStereo}{HTML}{D9822B}
\definecolor{cImu}{HTML}{2E8B57}
\definecolor{cLoop}{HTML}{8E4FB0}
\definecolor{cOther}{HTML}{8A8F98}
\definecolor{cInk}{HTML}{22262B}
\colorlet{cLine}{cInk!55}
\tikzset{
  >={Stealth[length=1.5mm,width=1.2mm]}, every picture/.style={font=\footnotesize, text=cInk, line width=0.5pt, line cap=round, line join=round},
  block/.style={draw=cLine, fill=white, rounded corners=.6pt, minimum height=6mm, inner sep=3pt, align=center},
  key/.style={block, draw=cOurs, fill=cOurs!9, line width=.7pt},
  net/.style={block}, stereo/.style={block, draw=cStereo}, imu/.style={block, draw=cImu}, loop/.style={block, draw=cLoop},
  data/.style={block, draw=none, fill=cInk!6}, band/.style={draw=none, fill=cInk!4, inner sep=4pt},
  pose/.style={circle, draw=cInk, fill=white, minimum size=5mm, inner sep=0pt},
  factor/.style={rectangle, fill=cInk, minimum size=1.5mm, inner sep=0pt},
  flow/.style={->, draw=cInk!75, line width=.5pt}, note/.style={font=\scriptsize, text=cInk}, panel/.style={font=\footnotesize\bfseries, text=cInk}}
\newif\ifedgestereo
\pgfkeys{/edges/.is family, /edges, stereo/.is if=edgestereo, sheets/.store in=\edgesheets, newest/.store in=\edgenewest, cells/.store in=\edgecells}
\newcommand{\edgearray}[5][]{%
  \pgfkeys{/edges, stereo=true, sheets=3, newest=, cells=cOurs!24, #1}%
  \pgfmathsetmacro{\edgeH}{#3*#4}\pgfmathsetmacro{\edgeT}{#2*#5}\pgfmathtruncatemacro{\edgeN}{#4-1}\pgfmathtruncatemacro{\edgeL}{#5-1}\pgfmathtruncatemacro{\edgeA}{(#5-1)/2}%
  \ifedgestereo\pgfmathsetmacro{\edgeW}{\edgeT+.06+#2}\else\let\edgeW\edgeT\fi
  \foreach \d in {\edgesheets,...,1} \draw[cInk!45, fill=white, line width=.4pt] (.09*\d,.09*\d) rectangle ++(\edgeW,\edgeH);
  \fill[white] (0,0) rectangle (\edgeW,\edgeH);
  \foreach \w in {0,...,\edgeN} {
    \foreach \l in {0,...,\edgeL} {
      \pgfmathtruncatemacro{\j}{\w+\l-\edgeA}\pgfmathtruncatemacro{\ok}{(\j >= 0) && (\j <= \edgeN)}\pgfmathtruncatemacro{\new}{(\w == \edgeN) || (\j == \edgeN)}%
      \def\c{cInk!5}\ifnum\ok=1 \let\c\edgecells \ifnum\new=1 \ifx\edgenewest\empty\else\let\c\edgenewest\fi\fi\fi
      \fill[\c] (\l*#2, {(\edgeN-\w)*#3}) rectangle ++(#2,#3); }
    \ifedgestereo \def\c{cStereo!60}\ifnum\w=\edgeN \ifx\edgenewest\empty\else\def\c{cStereo}\fi\fi \fill[\c] (\edgeT+.06, {(\edgeN-\w)*#3}) rectangle ++(#2,#3);\fi }
  \draw[white, line width=.5pt] (0,0) foreach \k in {1,...,#5} { (\k*#2,0) -- ++(0,\edgeH) } foreach \k in {1,...,\edgeN} { (0,\k*#3) -- ++(\edgeW,0) };
  \draw[cInk!70, line width=.4pt] (0,0) rectangle (\edgeW,\edgeH);}
\renewcommand{\paragraph}[1]{\par\addvspace{.9ex plus .4ex minus .2ex}\noindent\textbf{#1}\hskip .6em plus .1em\relax\ignorespaces}

\algtext*{EndFor}\algtext*{EndIf}
\makeatother
\setlist{leftmargin=1.2em,itemsep=2pt,topsep=3pt,parsep=0pt}
\makeatletter\@beginparpenalty=10000 \makeatother
\crefname{appendix}{Appendix}{Appendices}\Crefname{appendix}{Appendix}{Appendices}
\let\ieeeappendices\appendices
\renewcommand{\appendices}{\ieeeappendices\crefalias{section}{appendix}\crefalias{subsection}{appendix}}
\renewcommand{\sys}{OGAM-VO\xspace}
\title{Real-Time Stereo Visual Odometry with\\Learned Stereo Edges on Sparse Patches}
\author{\IEEEauthorblockN{\paperauthors}\IEEEauthorblockA{\paperaffiliation}}
\newcommand{\nwin}{N}
\newcommand{\npat}{M}
\newcommand{\life}{A}
\newcommand{\nlag}{(2\life{-}1)}
\newcommand{\proj}{\Pi}
\newcommand{\extr}{\mathbf{E}}
\newcommand{\cam}{\mathbf{K}}
\newcommand{\corr}{\mathbf{c}}
\newcommand{\ctx}{\mathbf{g}}
\newcommand{\Jac}{\mathbf{J}}
\newcommand{\lt}{\textsc{l}}
\newcommand{\rt}{\textsc{r}}
\DeclareMathOperator{\softmax}{Softmax}
\DeclareMathOperator{\diag}{diag}
\DeclareMathOperator{\LN}{LN}
\newsavebox{\extbox}
\newcommand{\fitbox}[2]{\sbox{\extbox}{#2}\ifdim\wd\extbox>#1\resizebox{#1}{!}{\usebox{\extbox}}\else\usebox{\extbox}\fi}
\begin{document}
\maketitle
\begin{abstract}
Deep Patch Visual Odometry (DPVO) has shown that tracking a sparse set of image patches with a recurrent network yields accurate camera motion at a fraction of the cost of dense optical flow. As a monocular method, however, it cannot recover metric scale.
In this paper, we present \sys, a learned stereo visual odometry system that extends sparse patch tracking to a calibrated stereo pair. For each patch, we introduce a single additional correspondence in the right image of the same stereo pair, which makes metric scale and patch depth observable without camera motion.
Previous systems obtain this correspondence either with a network trained on monocular video or with a matching step outside the network. In contrast, we design and train the recurrent update operator for this stereo correspondence. The operator encodes the correlation along the epipolar line with a dedicated encoder, aggregates stereo and temporal information for each patch, and is trained on synthetic stereo sequences through a differentiable bundle adjustment.
With a single network trained only on synthetic images, \sys achieves a mean scale error below 0.6\,\% on sequences recorded with a car, a legged robot, an aerial vehicle, and a handheld rig.
It obtains a mean absolute trajectory error of 0.166\,m on 16 legged-robot sequences of M3ED and 1.09\,m on KITTI 00--10. On an NVIDIA Jetson AGX Orin, it runs in real time on all four evaluated datasets.
\end{abstract}
\section{Introduction}
\suppressfloats[t]
\begin{figure}[t]
\centering
\includegraphics[width=\columnwidth]{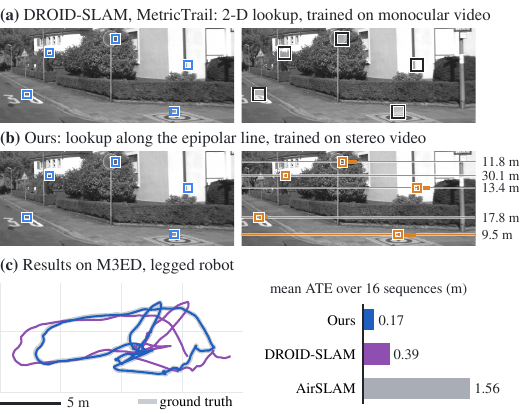}
\caption{\textbf{Learned stereo edges for sparse patch-based VO.} (a)~DROID-SLAM and MetricTrail use an operator trained on monocular video, which has not learned to match or weight stereo correspondences (schematic). (b)~Our operator is trained on stereo video and predicts metric depth from a single stereo pair, shown for KITTI~\cite{geiger2012kitti}. (c)~Trajectories on the M3ED~\cite{chaney2023m3ed} sequence with the largest error of DROID-SLAM, and mean absolute trajectory error (ATE), in matching colors.}
\label{fig:teaser}
\end{figure}
\label{sec:intro}

Visual odometry (VO) estimates the motion of a camera from its images and is a core component of autonomous robots~\cite{forster2017svo,engel2018dso,campos2021orbslam3}. For deployment on a robot, a VO system should be accurate, provide metric scale, and run in real time on the onboard computer.
Recent learned systems have substantially improved the accuracy of VO~\cite{wang2020tartanvo,peng2024dvislam,qiu2025macvo}. DROID-SLAM~\cite{teed2021droid} couples a recurrent update operator with a dense bundle adjustment (BA), and Deep Patch Visual Odometry (DPVO)~\cite{teed2023dpvo} has shown that tracking a sparse set of image patches is sufficient to reach the accuracy of the DROID-SLAM front end at a fraction of the computational cost.
However, DPVO is a monocular method. Its trajectory is therefore only defined up to an unknown scale, which can also drift over time.

A stereo camera with a known baseline can resolve this ambiguity~\cite{wang2017stereodso,teed2021droid,gao2026metrictrail,zhong2025stereodevo}. In a sparse patch-based system, it is sufficient to find each patch in the right image of the same stereo pair, since this correspondence constrains the metric depth of the patch independently of the camera motion.
Following the terminology of DPVO, we refer to the connection between a patch and an image in which it is matched as an \emph{edge}, and to the edge to the right image of the same stereo pair as a \emph{stereo edge}. The \emph{patch graph} is the set of all edges.

Stereo edges have been explored already in the literature. The public implementation of DROID-SLAM adds one per keyframe, the concurrent work MetricTrail~\cite{gao2026metrictrail} adds one per patch, and Stereo-DEVO~\cite{zhong2025stereodevo} uses one per patch for event cameras.
In all of these systems, however, the update operator is not trained for stereo: DROID-SLAM and MetricTrail apply an operator trained on monocular video to the right image, while Stereo-DEVO performs stereo matching outside the update operator. The authors of Stereo-DEVO also report that an operator trained on temporal matches fails for large disparities. Moreover, such an operator has not learned how to weight stereo matches relative to temporal matches. Without stereo training, we observe large errors on some difficult sequences (\cref{sec:ablation}).

In this paper, we propose \sys, a stereo VO system that extends sparse patch-based VO in three ways (\cref{fig:pipeline}). First, the recurrent update operator is designed and trained for the stereo edge. Second, a fixed-shape representation of the patch graph enables efficient inference and real-time operation on an embedded computer. Third, the number of iterations is adapted to the magnitude of the predicted corrections.

The correlation features of the stereo edge are restricted to the epipolar line (\cref{fig:teaser}) and processed by a dedicated encoder. The stereo edge then takes part in the two aggregation steps of the update operator, over the edges of a patch and over the edges between two images, so that stereo and temporal information about a patch is combined before the BA. In the BA, the stereo edge provides a direct, confidence-weighted measurement of inverse depth.
We train the operator on stereo video through a differentiable BA over multiple frames, which allows it to learn the relative weighting of stereo and temporal correspondences.

DPVO stores the patch graph as lists of edges, which are extended and filtered at every frame and re-indexed whenever a keyframe is removed.
We instead store the edges in an array of constant shape, in which the source frame, the patch, and the target frame of an edge are given implicitly by its position. As a result, all tensors have a constant shape, which enables inference with a statically compiled TensorRT model and a BA that is recorded once as a CUDA graph and replayed at every iteration.
To handle fast motion, we also adapt the number of iterations per frame, whereas DPVO performs a single one (\cref{sec:keyframes}).

\begin{figure*}[t]
\centering
\includegraphics[width=\textwidth]{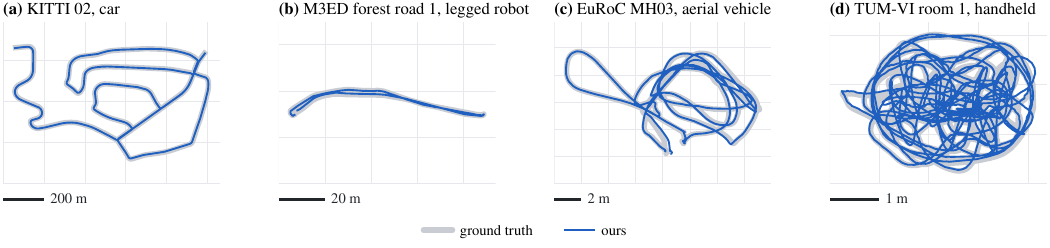}
\caption{\textbf{Estimated trajectories on the longest sequence of each dataset.} We show the run with the median ATE of three runs in top view after $\SE$ alignment. The ATE is 1.77\,m on KITTI 02, 0.288\,m on M3ED forest road 1, 0.152\,m on EuRoC MH03, and 0.061\,m on TUM-VI room 1.}
\label{fig:platforms}
\end{figure*}

We evaluate \sys on four datasets recorded with different platforms (\cref{fig:platforms}): KITTI~\cite{geiger2012kitti} (car), M3ED~\cite{chaney2023m3ed} (legged robot), EuRoC~\cite{burri2016euroc} (aerial vehicle), and the TUM-VI rooms~\cite{schubert2018tumvi} (handheld).
Using the same network weights, trained only on synthetic images, \sys achieves mean scale errors between 0.18 and 0.59\,\% and a mean absolute trajectory error (ATE) of 1.09\,m on KITTI 00--10, 0.166\,m on 16 sequences of M3ED, 0.086\,m on EuRoC, and 0.067\,m on the TUM-VI rooms.
On EuRoC, the dense systems DVI-SLAM~\cite{peng2024dvislam} and DROID-SLAM remain more accurate, with 0.066 and 0.080\,m.
On a Jetson AGX Orin, \sys runs at 40 frames per second on EuRoC.

In summary, our main contributions are:
\begin{itemize}[leftmargin=*,itemsep=1pt,topsep=2pt]
\item \textbf{A learned stereo edge for sparse patch-based VO.} We extend the recurrent update operator with a single stereo edge per patch, which has a dedicated epipolar correlation encoder, is aggregated jointly with the temporal edges, and is trained on stereo video through the BA (\cref{sec:edge,sec:agg,sec:ba,sec:training}). To the best of our knowledge, previous sparse patch-based systems rely on matching networks trained only on monocular video.
\item \textbf{A fixed-shape patch graph.} We replace the edge lists of DPVO with an array in which the indices are implicit, which eliminates index management and enables static compilation of the network and the solver (\cref{sec:graph}). In a monocular setting with the DPVO weights, the accuracy of our implementation on EuRoC is similar to that of the list-based implementation (\cref{tab:abl_graph}).
\item \textbf{An adaptive number of iterations.} We perform additional iterations of the update operator and the BA only as long as the predicted corrections are large and still have an effect on the poses. Slow motion thus requires a single iteration, while up to five are used for fast motion (\cref{sec:keyframes}).
\item \textbf{An extensive evaluation} on KITTI, M3ED, EuRoC, and TUM-VI, including a comparison with a stereo edge without stereo training and a runtime analysis on a Jetson AGX Orin (\cref{sec:exp,sec:ablation,sec:runtime}).
\end{itemize}

Our code and trained models will be released at \url{https://github.com/shadymeowy/ogam-slam}.
\section{Related Work}
\label{sec:related}

\paragraph{Learned visual odometry with recurrent updates.}
RAFT~\cite{teed2020raft} introduced the recurrent update operator for optical flow that forms the basis of many learned VO systems.
DROID-SLAM~\cite{teed2021droid} alternates this operator with a dense BA. For stereo input, the paper describes a frame graph that contains the left and right images with a fixed relative pose, whereas the released code only adds one dense edge from each keyframe to its own right image. The network is trained entirely on monocular video.
DVI-SLAM~\cite{peng2024dvislam} extends this scheme with feature-metric factors and, to the best of our knowledge, reports the most accurate learned stereo results on EuRoC without global BA or loop closing.
R3D3~\cite{schmied2023r3d3} generalizes the dense BA to calibrated multi-camera rigs with temporal, spatial, and spatio-temporal edges, where the edges between cameras provide metric scale.
DPVO~\cite{teed2023dpvo} replaces dense flow with sparse patches, and DPV-SLAM~\cite{lipson2024dpvslam} extends it with loop closing. Both are monocular.

\paragraph{Stereo constraints in sparse odometry.}
Combining temporal correspondences with a static stereo correspondence is well established in classical VO. Stereo DSO~\cite{wang2017stereodso} complements the temporal photometric residuals of each point with a static residual in the right image of its keyframe, which provides metric scale and is balanced against the temporal residuals by a constant factor.
The stereo edge has the same role in our BA. In our case, however, both the correspondence and its weight are predicted by the recurrent operator for each patch and at each iteration.

Among the systems based on DPVO, MetricTrail~\cite{gao2026metrictrail} is concurrent work and the most closely related to ours. It fine-tunes the DPVO weights on five monocular datasets, adds adapters to a frozen image backbone, and integrates metric depth predictions from an additional network. An optional stereo input is supported by adding, for each new patch, one edge to the right image of the same stereo pair. The match and the confidence of this edge are predicted by the same operator and 2-D correlation window as for the temporal edges, and no stereo data are used during training.
Stereo-DEVO~\cite{zhong2025stereodevo} addresses event cameras and builds on the monocular DEVO~\cite{klenk2024devo}. The stereo correspondence is obtained outside the update operator from feature similarity along the epipolar line and is added to the BA.
Like these systems and the implementation of DROID-SLAM, our method uses a single stereo edge to the right image of the same stereo pair. In contrast to them, our stereo edge is processed by a dedicated encoder within the update operator, is aggregated with the temporal edges at every iteration, and is trained end to end on stereo video.

\paragraph{Learning-based stereo odometry.}
Several methods train odometry networks on stereo data. Wang \etal~\cite{wang2018joint} jointly learn pose, depth, and optical flow from unlabeled stereo videos, and StereoVO~\cite{duan2023stereovo} directly regresses poses from stereo pairs.
SFVO~\cite{zhang2026sfvo} fine-tunes a pretrained matching network through a differentiable PnP solver, but estimates the motion between two consecutive stereo pairs without a sliding window.
iSLAM~\cite{fu2024islam} trains a stereo odometry network in a self-supervised manner using the residuals of a pose graph with inertial factors.
MAC-VO~\cite{qiu2025macvo} supervises matching and its uncertainty with ground-truth optical flow, separately from the pose optimization.
In contrast, our training loss is propagated to the update operator through a sliding-window BA that includes the stereo constraints.

\paragraph{One-dimensional correlation.}
RAFT-Stereo~\cite{lipson2021raftstereo} restricts the correlation lookup of a recurrent operator to the epipolar line, while CREStereo~\cite{li2022crestereo} alternates between 1-D and 2-D search to account for imperfect rectification.
These methods address dense stereo matching without pose estimation. We use the 1-D lookup only for the stereo edge and keep the 2-D correlation of DPVO for the temporal edges.

\paragraph{Online stereo calibration.}
The extrinsic calibration of a stereo rig can drift during operation and may be estimated online. Dang \etal~\cite{dang2009continuous} estimate the camera parameters with an iterated Kalman filter that combines bundle adjustment, epipolar, and trilinear constraints, and Hansen \etal~\cite{hansen2012online} estimate five extrinsic parameters from sparse stereo matches with a Kalman filter.
We follow the same idea and optionally estimate the relative yaw angle between the cameras, referred to as the \emph{stereo yaw} in the following, as an additional state in the BA, since this angle has the largest influence on depth.

\paragraph{Classical and embedded systems.}
ORB-SLAM3~\cite{campos2021orbslam3}, VINS-Fusion~\cite{qin2019vinsfusion}, BASALT~\cite{usenko2020basalt}, and SVO~\cite{forster2017svo} are widely used systems with hand-crafted front ends, and SOFT2~\cite{cvisic2023soft2} is the most accurate camera-only method on the KITTI odometry benchmark at the time of writing.
Several systems target embedded computers. cuVSLAM~\cite{korovko2025cuvslam} implements a classical stereo pipeline on the GPU, AirSLAM~\cite{xu2025airslam} combines learned features with a classical back end, and PokeVIO~\cite{yin2026pokevio} accelerates visual-inertial odometry based on DPVO with a 1-bit network. We compare the reported runtimes in \cref{sec:runtime}.

\paragraph{Comparative summary.}
\Cref{tab:comparison} compares \sys with the most closely related systems, all of which combine a recurrent update operator with a BA.
DROID-SLAM, DVI-SLAM, and MetricTrail match the right image within the update operator, but their operators are trained only on monocular video. Stereo-DEVO obtains the stereo correspondence outside the update operator, and DPVO and PokeVIO use a single camera.
In contrast, the update operator of \sys performs the stereo matching and is trained on stereo video, and the complete system runs in real time on an embedded computer.

\begin{table}[t]
\centering
\caption{\textbf{Comparison of \sys with related systems} that combine a recurrent update operator with a BA.}
\label{tab:comparison}
\fitbox{\columnwidth}{\small{\footnotesize\setlength{\tabcolsep}{3pt}%
\begin{tabular}{@{}c@{}}
\begin{tabular*}{3.35in}{@{}l@{\hspace{4pt}\extracolsep{\fill}}ccccc@{}}
\toprule
Method & \shortstack{\strut Sparse\\\strut patches} & \shortstack{\strut Stereo\\\strut input} & \shortstack{\strut Stereo match\\\strut in operator} & \shortstack{\strut Stereo\\\strut training} & \shortstack{\strut Real time\\\strut on Orin} \\
\midrule
DROID-SLAM\,\cite{teed2021droid} & -- & \checkmark & \checkmark & -- & -- \\
DVI-SLAM\,\cite{peng2024dvislam} & -- & \checkmark & \checkmark & -- & -- \\
DPVO\,\cite{teed2023dpvo} & \checkmark & -- & -- & -- & -- \\
MetricTrail\,\cite{gao2026metrictrail} & \checkmark & \checkmark & \checkmark & -- & -- \\
Stereo-DEVO\,\cite{zhong2025stereodevo} & \checkmark & \checkmark & -- & -- & -- \\
PokeVIO\,\cite{yin2026pokevio} & \checkmark & -- & -- & -- & \checkmark \\
\textbf{Ours} & \checkmark & \checkmark & \checkmark & \checkmark & \checkmark \\
\bottomrule
\end{tabular*}\\
\noalign{\vskip 3pt}\parbox[t]{3.35in}{\scriptsize\raggedright Real time on Orin: reported on a Jetson AGX Orin. --: no or not reported.\strut}
\end{tabular}}%
}
\end{table}
\section{Method}
\label{sec:method}

\begin{figure*}[hbt!]
\centering
\fitbox{\textwidth}{\input{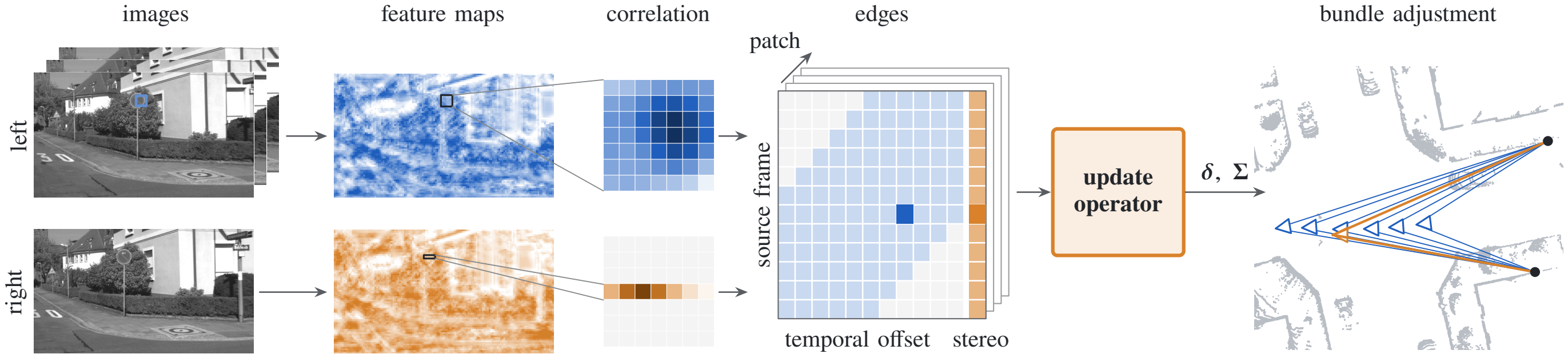}}
\caption{\textbf{System overview.} Each patch is correlated with the neighboring left images in a $7{\times}7$ window (blue) and with its own right image along the epipolar line (orange). From the edges, stored in a tensor of constant shape, the update operator predicts corrections $\flow$ and confidences $\conf$ for the bundle adjustment.}
\label{fig:pipeline}
\end{figure*}

An overview of our method is given in \cref{fig:pipeline}. \sys estimates the metric poses of a stereo camera and the inverse depths of sparse image patches in a sliding window.
For each new stereo pair, an image encoder computes the feature maps of both images, and patches are selected in the left image. Each patch is connected to the left images of the neighboring frames by temporal edges and to the right image of its own stereo pair by a stereo edge.
In every iteration, the update operator predicts a correction and a confidence for each edge from its correlation features (\cref{sec:agg}), and a BA updates the poses and depths accordingly (\cref{sec:ba}).
Our method differs from DPVO, which we summarize in \cref{sec:brief}, in two main aspects. First, all edges are stored in an array of constant shape, which enables efficient inference (\cref{sec:graph}). Second, the update operator processes the stereo edge jointly with the temporal edges (\cref{sec:edge}) and is trained on stereo video (\cref{sec:training}).

\subsection{Background: Patch-Based Visual Odometry}
\label{sec:brief}

We follow the notation of DPVO~\cite{teed2023dpvo}.
The state consists of a sliding window of $\nwin$ frames with world-to-camera poses $\T_i\in\SE$ and $\npat$ square patches in the left image of each frame. Each patch covers $3{\times}3$ pixels of the feature map, which we refer to as feature pixels.
A patch $k$ with source frame $i$ is parameterized by its pixel coordinates $\pat_k$ and a single inverse depth $\idepth_k$ shared by its nine pixels.
All coordinates refer to the feature maps, which have one quarter of the image resolution.
Let $v\in\{\lt,\rt\}$ denote the left or right camera, $\cam_v$ its rectified pinhole intrinsics, and $\extr_v$ the transform from the left camera to camera $v$, so that $\extr_\lt$ is the identity.
The reprojection of the patch into camera $v$ of frame $j$ is given by
\begin{equation}
\pat'_{kjv} = \proj\!\left(\cam_v,\; \extr_v\,\T_j\,\T_i^{-1}\,\proj^{-1}(\cam_\lt,\pat_k,\idepth_k)\right),
\label{eq:reproj}
\end{equation}
where $\proj^{-1}$ maps a pixel $(x,y)$ to the homogeneous point $\big(\tfrac{x-c_x}{f_x},\tfrac{y-c_y}{f_y},1,\idepth\big)$, and $\proj$ denotes the perspective projection.

An \emph{edge} connects a patch to a target image in which it is matched.
At each iteration, the features of the patch are correlated with the feature map of the target image in a neighborhood of the reprojection in \cref{eq:reproj}.
The correlation features consist of a $7{\times}7$ window for each of the nine patch pixels on two pyramid levels, the feature map itself and a $4{\times}4$ average-pooled version of it.
Based on these features, a recurrent update operator predicts a 2-D correction $\flow$ and a confidence $\conf=\diag(\omega_x,\omega_y)$ with $\omega_x,\omega_y\in(0,1)$ for each edge. A bundle adjustment then updates poses and depths to agree with the corrected reprojections.
We refer to one application of the update operator followed by the BA as one \emph{iteration}.

\subsection{Improving Efficiency: Fixed-Shape Patch Graph}
\label{sec:graph}

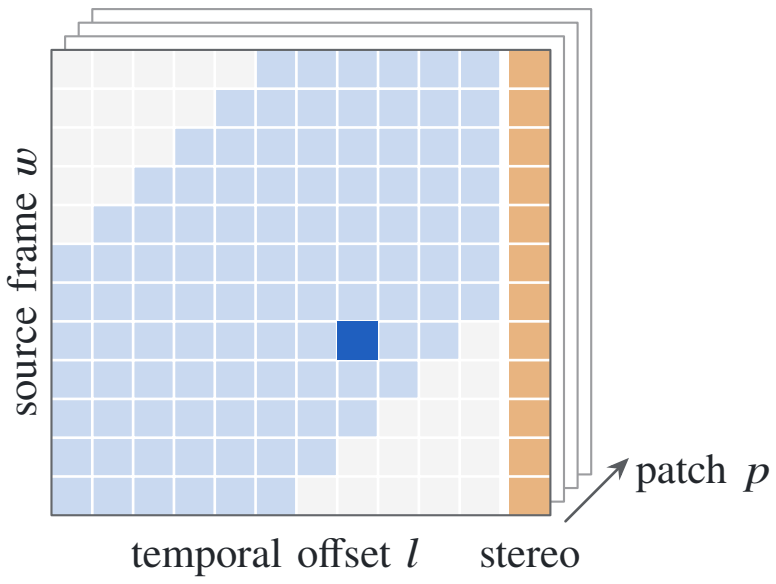
\begin{figure}[t]
\centering
\fitbox{\columnwidth}{\begin{tikzpicture}[x=1cm, y=1cm, num/.style={inner sep=0pt, minimum width=7mm, minimum height=3.1mm}]
  \def\cs{0.27}
  \node[anchor=base west, inner sep=0pt] at (0, 3.62) {\textbf{(a)} Edge list};
  \foreach \x/\t in {.42/source, 1.3/target, 2.12/patch} \node[num, anchor=base] at (\x, 3.02) {\t};
  \draw[cInk, line width=.4pt] (0, 2.9) -- (2.5, 2.9);
  \fill[cOurs] (0, 1.79) rectangle (2.5, 2.12);
  \foreach \i/\a/\b/\c in {0/3/5/290, 1/5/4/481, 3/8/6/770, 4/2/7/193, 5/9/9/866, 6/4/1/412}
    \foreach \v/\x in {\a/.42, \b/1.3, \c/2.12} \node[num] at (\x, {2.67-.36*\i}) {\v};
  \foreach \v/\x in {7/.42, 9/1.3, 675/2.12} \node[num, text=white] at (\x, 1.95) {\v};
  \node at (1.3, .22) {$\vdots$};
  \begin{scope}[shift={(3.67,0)}]
    \node[anchor=base west, inner sep=0pt] at (-.42, 3.62) {\textbf{(b)} Ours: fixed-shape array};
    \def\ch{0.2565}
    \edgearray{\cs}{\ch}{12}{11}
    \fill[cOurs] (7*\cs, 4*\ch) rectangle ++(\cs,\ch);
    \node[rotate=90, anchor=south, inner sep=2pt] at (-.02, 6*\ch) {source frame $w$};
    \node[anchor=base, inner sep=0pt] at (5.5*\cs, -.34) {temporal offset $l$};
    \node[anchor=base, inner sep=0pt] at (11.5*\cs+.06, -.34) {stereo};
    \draw[flow] (12*\cs+.16, -.04) -- node[pos=.75, anchor=west, inner sep=4pt] {patch $p$} ++(.42,.42);
  \end{scope}
\end{tikzpicture}%
}
\caption{\textbf{Edge list and fixed-shape patch graph.} (a)~DPVO stores three indices per edge in lists of variable length. (b)~In our array, the indices are implicit: for $\life=6$, the entry $(w,p,l)=(7,3,7)$ corresponds to patch 3 of frame 7, i.e., patch 675 in (a), observed in frame 9. The target frames of gray entries lie outside the window.}
\label{fig:graph_dense}
\end{figure}

DPVO represents the patch graph as lists that contain the source frame, the target frame, and the patch of each edge.
These lists are extended for every new frame, filtered when edges expire, and re-indexed when a keyframe is removed, and their length varies over time.
The network and the solver therefore cannot be compiled directly for fixed tensor shapes, which complicates real-time operation on an embedded computer.

We exploit the regular structure of the graph instead.
Let $\life$ denote the patch lifetime. Each patch is matched to all frames that are fewer than $\life$ frames away from its source frame, which gives $2\life-1$ temporal offsets. In addition, it is matched once to the right image of its own stereo pair (\cref{sec:edge}).
All edges can therefore be stored in an array with the axes
\begin{equation}
[\,w,\; p,\; l\,],\quad 0\le w<\nwin,\;\, 0\le p<\npat,\;\, 0\le l<2\life,
\label{eq:array}
\end{equation}
which correspond to the source frame, the patch, and the target image. For the array indices, we write $w$ for the source frame $i$ and $p$ for the index of a patch $k$ within its source frame.
The entries with $l<2\life-1$ represent the temporal edges from patch $p$ of frame $w$ to the left image of frame
\begin{equation}
j(w,l) = w + l - (\life-1).
\label{eq:target}
\end{equation}
The last entry, $l=2\life-1$, represents the stereo edge to the right image of frame $w$.
Since the target image follows directly from the array position, no edge indices have to be stored (\cref{fig:graph_dense}).
Poses, patches, and feature maps are kept in ring buffers, whereas the hidden states of the edges (\cref{sec:agg}) are stored in the order of the window and are shifted when it advances.

Temporal entries whose target frame lies outside the window are invalid.
They are identified by a mask of size $\nwin{\times}\nlag$,
\begin{equation}
m_{w,l} = \begin{cases}1 & \text{if } 0\le j(w,l)<\nwin,\\ 0 & \text{otherwise,}\end{cases}
\label{eq:mask}
\end{equation}
which is identical for all patches. It is constant over the entire sequence, because we initialize the full window with the first frame (\cref{sec:keyframes}).
Masked entries are excluded from all aggregations in the network and receive zero weight in the BA.

\paragraph{Constant tensor shapes.}
With this representation, edges are neither added nor removed. When the window advances, the array is shifted by one row, the oldest row is discarded, and the row of the new frame is initialized with zero hidden states.
The groups of edges over which the update operator aggregates (\cref{sec:agg}) are also fixed, since the edges of a patch and the edges of a frame pair each correspond to an axis of the array.
The index search and scatter operations of a list-based implementation are thus replaced by a Softmax along an axis, and temporally adjacent edges are accessed by a shift of one element.
A drawback is that masked entries are still processed. In our default configuration, they make up about a quarter of all combinations of frame and offset.
In return, the memory consumption and the computational cost per iteration are constant and known in advance (\cref{app:ba}), while the number of iterations per frame depends on the motion (\cref{sec:keyframes}).

\subsection{Extending to Stereo with Stereo Edges}
\label{sec:edge}

With temporal edges only, the graph describes a monocular system, whose trajectory has no metric scale. In the following, we extend the graph to stereo input and describe the geometry and the correlation features of the additional edges.

In addition to its $2\life-1$ temporal edges, each patch has one edge to the right image of the same stereo pair, which we call the \emph{stereo edge}. This results in $2\nwin\npat\life$ edges per iteration.

\paragraph{Metric scale from a single edge.}
For the stereo edge, the relative pose $\T_j\T_i^{-1}$ in \cref{eq:reproj} is the identity.
For a rectified stereo pair with baseline $b$, the patch center $(x,y)$ is therefore reprojected to
\begin{equation}
\pat'_{k,\rt} = \big(x - f_x\, b\, \idepth_k,\;\; y\big),
\label{eq:disp}
\end{equation}
which is independent of the camera poses and linear in the inverse depth.
The temporal reprojections are invariant to a joint scaling of all translations $\tr_i$ by $\s$ and all inverse depths $\idepth_k$ by $1/\s$. In contrast, \cref{eq:disp} is not invariant to this scaling, since the baseline $b$ is known.
A single stereo edge per patch is thus sufficient to determine the metric scale. Moreover, it constrains the depth of every patch, including those of the most recent frame, without requiring camera motion, similar to the static residuals in Stereo DSO~\cite{wang2017stereodso}.
Additional edges to the right images of other frames are possible, but would increase the size of the graph.
\Cref{eq:disp} assumes ideal rectification. If the stereo yaw is estimated (\cref{sec:ba}), we use \cref{eq:reproj} with the current estimate of $\extr_\rt$.

\paragraph{Epipolar correlation encoder.}
For a rectified stereo pair, the correct match lies on the same image row as the patch, and the remaining rows of the $7{\times}7$ correlation window contain only incorrect candidates.
We therefore only use the correlation along the epipolar line. On the coarse pyramid level, one row covers 16 image rows, so that some information from the neighborhood of the epipolar line is retained. The influence of inaccurate rectification is discussed in \cref{sec:limits}.
Since the correlation along a line has different statistics than the correlation over a window, we process it with an epipolar correlation encoder $\phi_\rt$, which has the same architecture as the temporal correlation encoder $\phi_\lt$ but separate weights (\cref{fig:architecture}c).
The vertical components of the predicted correction and confidence are set to zero for the stereo edge.

\subsection{Fusing Stereo and Temporal Information: Update Operator}
\label{sec:agg}

\begin{figure*}[t]
\centering
\fitbox{\textwidth}{\input{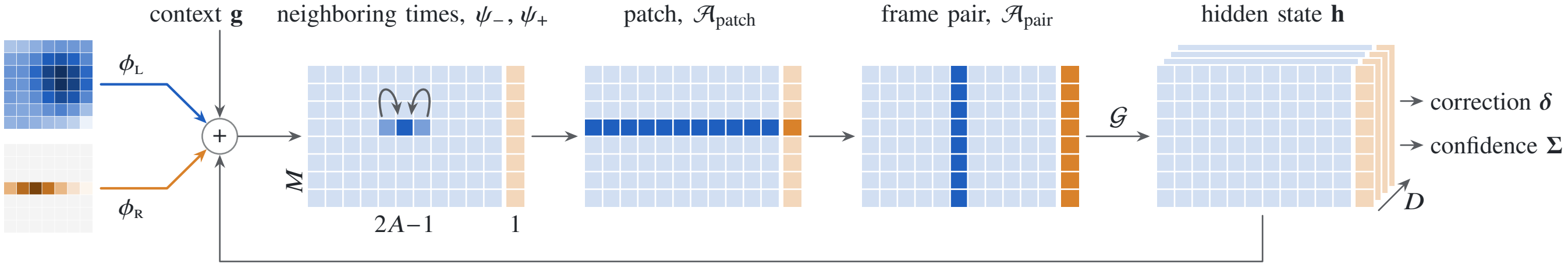}}
\caption{\textbf{Update operator.} Rows are the patches of one frame, with temporal edges in blue and the stereo edge in orange. Dark cells exchange information: temporally adjacent edges, all edges of a patch, and all edges of a frame pair.}
\label{fig:update_op}
\end{figure*}

The update operator maintains a hidden state with $D$ channels for each edge.
With the array in \cref{eq:array}, the hidden states form a tensor of size $[\nwin,\npat,2\life,D]$ (\cref{fig:update_op}).
For an edge $e$ of patch $k(e)$ to an image of camera $v(e)$, let $\hid_e$ denote the hidden state, $\corr_e$ the correlation features, and $\ctx_{k(e)}$ the context features of the patch from the image encoder (\cref{sec:training}). The update is computed as
\begin{align}
\mathbf{x}_e &= \LN\!\left(\hid_e + \ctx_{k(e)} + \phi_{v(e)}(\corr_e)\right), \label{eq:inject}\\
\mathbf{x}_e &\leftarrow \mathbf{x}_e + \psi_-(\mathbf{x}_{e-}), \quad \mathbf{x}_e \leftarrow \mathbf{x}_e + \psi_+(\mathbf{x}_{e+}), \label{eq:time}\\
\mathbf{x}_e &\leftarrow \mathbf{x}_e + \mathcal{A}_{\text{patch}}(\mathbf{x})_e, \quad \mathbf{x}_e \leftarrow \mathbf{x}_e + \mathcal{A}_{\text{pair}}(\mathbf{x})_e, \label{eq:agg}\\
\hid_e &\leftarrow \mathcal{G}(\mathbf{x}_e). \label{eq:gru}
\end{align}
Here, $\LN$ denotes layer normalization, $\psi_-$ and $\psi_+$ are two-layer perceptrons, and $e-$ and $e+$ are the edges of the same patch to the previous and the next frame.
\Cref{eq:time} is applied to temporal edges only, and missing neighbors are ignored.
$\mathcal{G}$ consists of two residual blocks $\mathbf{x}+\sigma(\mathbf{W}\mathbf{x})\odot \mathrm{MLP}(\mathbf{x})$, each preceded by layer normalization, where $\mathbf{W}$ is a linear layer, $\sigma$ is the sigmoid function and $\odot$ the element-wise product.
Both aggregation steps follow DPVO and compute a Softmax-weighted sum over a group of edges $\mathcal{N}(e)$, which is then distributed to all edges of the group,
\begin{equation}
\mathcal{A}(\mathbf{x})_e = \mathbf{W}_3\sum_{e'\in\mathcal{N}(e)} \softmax_{e'}\big(\mathbf{W}_2\,\mathbf{x}_{e'}\big)\odot \mathbf{W}_1\,\mathbf{x}_{e'},
\label{eq:softagg}
\end{equation}
where $\mathbf{W}_1$, $\mathbf{W}_2$, and $\mathbf{W}_3$ are linear layers with bias and separate weights for each aggregation, the Softmax is computed per channel, and masked edges are excluded.
For $\mathcal{A}_{\text{patch}}$, a group contains all temporal edges of a patch \emph{and} its stereo edge, which corresponds to the last axis of the array.
For $\mathcal{A}_{\text{pair}}$, a group contains the $\npat$ edges with the same source frame and the same target image, which corresponds to the patch axis. The stereo edges of a frame form one such group.
Finally, as in DPVO, the correction and the confidence are predicted from the updated hidden state by two output heads,
\begin{equation}
\flow_e = \mathbf{W}_\delta\,\mathrm{ReLU}(\hid_e),\quad (\omega_{e,x},\omega_{e,y}) = \sigma\!\left(\mathbf{W}_\omega\,\mathrm{ReLU}(\hid_e)\right).
\label{eq:heads}
\end{equation}

\paragraph{Differences from DPVO.}
\Cref{eq:inject,eq:time,eq:agg,eq:gru,eq:softagg,eq:heads} have the same structure as in DPVO. Our contributions are the separate correlation encoder $\phi_\rt$ for the stereo edge in \cref{eq:inject}, the inclusion of the stereo edge in both aggregation steps in \cref{eq:agg}, and the formulation on the fixed-shape array.

\paragraph{Joint aggregation of stereo and temporal edges.}
Stereo information could also be fused only in the BA, as in Stereo-DEVO. We include the stereo edge in both aggregation steps for two reasons.
First, the temporal and stereo edges of a patch observe the same surface point and share the same inverse depth. An incorrect depth therefore affects all of them consistently, and patches with repetitive texture or occlusions are ambiguous in all views. The patch aggregation allows the operator to take this joint evidence into account before predicting corrections and confidences, whereas the BA only has access to the final predictions.
Second, the stereo edges of a frame are subject to the same calibration errors, and the pair aggregation allows each stereo match to be compared with those of the other patches.
Since the stereo edge is an additional element along an existing axis of the array, no further network modules are required.

\subsection{Bundle Adjustment with Stereo Edges}
\label{sec:ba}

The predicted correction defines a target position $\hat{\pat}_e = \pat'_e + \flow_e$ for each patch center, where $\pat'_e$ is the reprojection in \cref{eq:reproj} for the current state.
The BA minimizes the weighted reprojection error
\begin{equation}
\sum_{e}\; \big\|\,\hat{\pat}_e - \pat'_e(\T,\idepth)\,\big\|^2_{\conf_e}
\label{eq:cost}
\end{equation}
with respect to the inverse depths $\idepth$ of all patches in the window and the poses of the most recent half of the frames, where $\|\mathbf{r}\|^2_{\conf}=\mathbf{r}^\top\conf\,\mathbf{r}$.
The older poses are kept fixed, which also fixes the gauge.
Edges are excluded if the point is too close to the target camera, the residual is too large, or the projection lies far outside the image (\cref{app:ba}).
We do not use an additional robust loss, since outliers are down-weighted by the learned confidences.

\paragraph{Jacobians.}
Let $\T_{e}=\extr_v\T_j\T_i^{-1}$ with translation $\tr_e$, and let $\mathbf{X}=(X,Y,Z)$ denote the point in the target camera with homogeneous coordinate $\idepth$.
Using a left perturbation $\T\leftarrow\exp(\bm{\xi})\,\T$ and $\Jac_\Pi=\partial\proj/\partial\mathbf{X}$, the derivatives of $\pat'_e$ are
\begin{align}
\Jac_X &= \Jac_\Pi\,\big[\,\idepth\,\mathbf{I}\;\big|\,-[\mathbf{X}]_\times\big], & \Jac_{\idepth} &= \Jac_\Pi\,\tr_e, \nonumber\\
\Jac_j &= \Jac_X\,\mathrm{Ad}(\extr_v), & \Jac_i &= -\Jac_X\,\mathrm{Ad}(\T_e).
\label{eq:jac}
\end{align}
where $[\cdot]_\times$ is the skew-symmetric matrix and $\mathrm{Ad}$ the adjoint of $\SE$.
For the stereo edge, $i=j$ and $\T_e=\extr_\rt$, so that $\Jac_i+\Jac_j=0$. The residual is thus independent of the poses and only constrains the inverse depth, with $\Jac_{\idepth}=(-f_x b,\,0)^\top$ according to \cref{eq:disp}.
Each stereo edge thus only adds $\omega_{e,x}(f_x b)^2$ to the corresponding diagonal element of $\mathbf{H}_{\idepth\idepth}$ and a term to $\mathbf{b}_\idepth$ in \cref{eq:normal}. The additional computational cost in the solver is negligible, and the predicted confidence directly determines the weight of the stereo depth measurement relative to the temporal edges.

\paragraph{Solving the normal equations.}
Accumulating all edges yields the normal equations of a Gauss-Newton step,
\begin{equation}
\begin{bmatrix}\mathbf{H}_{\xi\xi} & \mathbf{H}_{\xi \idepth}\\ \mathbf{H}_{\xi \idepth}^\top & \mathbf{H}_{\idepth\idepth}\end{bmatrix}
\begin{bmatrix}\Delta\bm{\xi}\\ \Delta\idepth\end{bmatrix}
=\begin{bmatrix}\mathbf{b}_\xi\\ \mathbf{b}_\idepth\end{bmatrix},
\label{eq:normal}
\end{equation}
where $\mathbf{H}_{\idepth\idepth}$ is diagonal, since each residual depends on a single patch.
With $\mathbf{Q}=(\mathbf{H}_{\idepth\idepth}+\varepsilon_\idepth\mathbf{I})^{-1}$, the inverse depths are eliminated using the Schur complement,
\begin{align}
\mathbf{S} &= \mathbf{H}_{\xi\xi}-\mathbf{H}_{\xi \idepth}\mathbf{Q}\mathbf{H}_{\xi \idepth}^\top, \nonumber\\
\big(\mathbf{S}+\varepsilon_\xi\diag(\mathbf{S})+\mathbf{I}\big)\Delta\bm{\xi} &= \mathbf{b}_\xi-\mathbf{H}_{\xi \idepth}\mathbf{Q}\mathbf{b}_\idepth, \label{eq:schur}\\
\Delta\idepth &= \mathbf{Q}\,(\mathbf{b}_\idepth-\mathbf{H}_{\xi \idepth}^\top\Delta\bm{\xi}). \nonumber
\end{align}
Here, $\varepsilon_\idepth$ is a small absolute damping of the inverse depths, $\varepsilon_\xi$ is a small relative damping of the poses, and the identity adds a constant absolute damping to the pose update. The reduced system is small and is solved by Cholesky factorization.
At each iteration, we perform two Gauss-Newton steps with the same targets and confidences and re-evaluate residuals and Jacobians for the second step. The depth of a patch without valid edges remains unchanged.

\paragraph{Stereo yaw.}
A small rotation of the right camera about its vertical axis shifts all disparities by approximately the same amount, so that small calibration errors result in depth and scale errors.
We refer to this angle $\theta$ as the \emph{stereo yaw} and optionally estimate it as an additional state. It affects $\extr_\rt$ and thus only the stereo edges.
Let $a$ and $g$ denote the diagonal element and the right-hand side corresponding to $\theta$ after the depths have been eliminated as in \cref{eq:schur}. For fixed poses, the update of the angle is
\begin{equation}
\Delta\theta = \frac{g+\Lambda(\bar\theta-\theta)}{a+\Lambda},
\label{eq:yaw}
\end{equation}
where $\bar\theta$ and $\Lambda$ are the mean and the information of a prior. The pose update is then computed for the given $\Delta\theta$.
The prior propagates the yaw estimate over time. It is centered at the previous estimate, and its information is updated after each frame as
\begin{equation}
\Lambda \leftarrow \Big(\big(\Lambda+\alpha\,a\big)^{-1} + q^2\Big)^{-1},
\label{eq:yawprior}
\end{equation}
where $q$ is the standard deviation of a random walk per frame. The factor $\alpha<1$ heuristically accounts for the fact that the same measurements remain in the window for multiple frames.

\subsection{Adaptive Iterations and Keyframes}
\label{sec:keyframes}

\paragraph{Adaptive number of iterations.}
While DPVO performs one iteration per frame, we perform up to four additional iterations as long as the mean correction, weighted by the average of the two confidence components, exceeds a threshold.
We also stop if an additional iteration has only a small effect on the poses, i.e., if $\Delta\bm{\xi}^\top\mathbf{S}\,\Delta\bm{\xi}$, summed over both Gauss-Newton steps, falls below a second threshold (\cref{app:ba}).
Consequently, slow motion requires a single iteration, whereas more iterations are used for fast motion.

\paragraph{Initialization and keyframe selection.}
New patches are initialized with the median inverse depth of the patches in the most recent frames, which is corrected by the stereo edge from the first iteration on.
At the beginning of a sequence, the entire window is filled with newly sampled patches from the first frame, and additional iterations are performed. Metric depth is therefore available from the first frame and metric motion from the second.
The selection of keyframes follows DPVO. Details are given in \cref{app:keyframes}.
\subsection{Training on Stereo Video}
\label{sec:training}

The public weights of DPVO do not include an encoder for epipolar correlation features, and its update operator has only been trained on edges between images of a single camera. We therefore fine-tune the operator on the patch graph with one stereo edge per patch, starting from these weights.
We train exclusively on synthetic stereo sequences of TartanAir~V2~\cite{wang2020tartanair,tartanairv2}. The images of the evaluation datasets are not used to train the network, but only for model selection (\cref{sec:protocol}).

\paragraph{Supervision.}
Each training sample is a short stereo clip, which is processed with the same iteration and keyframe rules as during inference (\cref{app:training}).
After the BA of each iteration, we supervise the estimated poses and inverse depths with a flow loss and a pose loss similar to those of DPVO, which are defined in \cref{app:training}.
In contrast to monocular training, we do not align the scale of the estimate with the ground truth. Scale errors are thus penalized directly and can only be corrected through the stereo edges.
Corrections and confidences are not supervised directly. The confidences are learned only through their effect on the BA solution.

Gradients are propagated from poses and depths through the Schur complement in \cref{eq:schur} to the corrections and confidences, and further through the update operator and the correlation to the image encoder.
As in DPVO, poses and depths are detached between iterations, whereas the hidden state is not, and gradients are propagated to the image encoder only for a random subset of the edges.
Unlike DPVO, we additionally detach the linearization point of each of the two Gauss-Newton steps.

\paragraph{Image encoder.}
The image encoder of DPVO applies residual blocks at half and quarter resolution. For faster inference, we replace it with two plain convolutional networks, one for matching features and one for context features, that operate only at quarter resolution. Each network consists of a strided convolution, six RepVGG blocks~\cite{ding2021repvgg}, whose branches are fused into a single $3{\times}3$ convolution for deployment, and a $1{\times}1$ output layer (\cref{app:network}).
For the right image, only the matching features are computed.
Compared to the encoder of DPVO, our encoder has more parameters (0.48 vs.\ 0.38 million) but requires 24\,\% fewer multiply-accumulate operations. With TensorRT on the AGX Orin, network inference for a $640{\times}400$ stereo pair takes 2.38\,ms instead of 5.81\,ms.

\paragraph{Training schedule.}
The network is trained in four stages.
(1)~Starting from the DPVO weights, we fine-tune the update operator and the DPVO image encoder on a larger graph that connects each patch to both cameras at all time steps of its lifetime. This graph provides more stereo correspondences and uses an additional aggregation over the edges of a patch in both cameras.
(2)~We transfer the operator to the proposed graph with a single stereo edge, in which the patch aggregation replaces this additional aggregation. The epipolar correlation encoder $\phi_\rt$ is initialized with the weights of the temporal correlation encoder $\phi_\lt$, and the image encoder is frozen.
(3)~We distill our image encoder from the image encoder of stage~1.
(4)~We jointly train the update operator and our image encoder through the BA.
Further details, including the number of steps, learning rates, and data augmentation, are given in \cref{app:training}.
\section{Implementation}
\label{sec:impl}

\sys is implemented in C++ and CUDA. The entire state is kept in GPU memory, and only a few scalar values are transferred to the CPU: the criteria that determine whether another iteration is performed, the estimated stereo yaw, and, once per frame, the new pose and the optical flow used for keyframe selection.

\paragraph{Network inference.}
The image encoder and the update operator are deployed with TensorRT~\cite{tensorrt}. Since the patch graph has a constant shape, no dynamic axes or index lists are required. The exported models use 16-bit floating point precision, with 32-bit precision for operations that require a larger numerical range.

\paragraph{CUDA kernels.}
The correlation of both cameras and both pyramid levels is computed in a single kernel. Because the correlation windows of the nine pixels of a patch overlap, their union is loaded once and interpolated afterwards.
One Gauss-Newton step of the BA consists of five kernels and two matrix products, which are recorded once as a CUDA graph and replayed at every iteration.
\section{Experiments}
\label{sec:exp}

\subsection{Experimental Setup}
\label{sec:protocol}

\begin{table*}[t]
\centering
\caption{\textbf{Stereo odometry on KITTI 00--10.} The results are grouped by metric and alignment. \sys performs on par with the recalibrated SOFT2 in terms of $t_{\text{rel}}$ and achieves a lower mean ATE than the published results.}
\label{tab:kitti}
\fitbox{\textwidth}{\small{\footnotesize\setlength{\tabcolsep}{4.3pt}%
\begin{tabular}{@{}c@{}}
\begin{tabular*}{7in}{@{}l@{\hspace{4pt}\extracolsep{\fill}}rrrrrrrrrrr@{\hspace{8pt}}rr@{\hspace{8pt}}r@{}}
\toprule
Method & 00 & 01 & 02 & 03 & 04 & 05 & 06 & 07 & 08 & 09 & 10 & \shortstack{\strut Mean\\\strut (11)} & \shortstack{\strut w/o 03\\\strut (10)} & \shortstack{\strut $r_\mathrm{rel}$\\\strut (10)} \\
\midrule
\multicolumn{14}{@{}l}{\emph{Relative translation error $t_\mathrm{rel}$ (\%); last column: mean relative rotation error $r_\mathrm{rel}$ ($^\circ$/100\,m)}} \\
Stereo DSO\,\cite{wang2017stereodso} & 0.84 & 1.43 & 0.78 & 0.92 & 0.65 & 0.68 & 0.67 & 0.83 & 0.98 & 0.98 & \best{0.49} & \second{0.84} & 0.83 & 0.21 \\
ORB-SLAM2, recalibrated\,\cite{murartal2017orbslam2} & 0.57 & 1.23 & 0.54 & -- & \second{0.42} & 0.56 & 0.39 & 0.43 & 0.86 & 0.75 & 0.58 & -- & 0.63 & 0.17 \\
SOFT2\,\cite{cvisic2023soft2} & 0.68 & 1.07 & 0.73 & -- & 0.55 & 0.61 & 0.60 & 0.50 & 1.00 & 0.75 & 0.65 & -- & 0.71 & 0.22 \\
SOFT2, recalibrated\,\cite{cvisic2023soft2} & \second{0.47} & \second{0.73} & \best{0.50} & -- & \best{0.30} & \second{0.38} & \second{0.38} & \best{0.30} & \second{0.80} & \second{0.59} & 0.58 & -- & \second{0.50} & \best{0.12} \\
BASALT\,\cite{usenko2020basalt}$^\dagger$ & 0.75 & 11.63 & 0.88 & 0.99 & 1.20 & 0.80 & 1.07 & 0.82 & 1.04 & 0.99 & 0.65 & 1.89 & 1.98 & 0.30 \\
DROID-SLAM\,\cite{teed2021droid}$^\dagger$ & 0.91 & 18.45 & 0.94 & 0.85 & 0.48 & 0.68 & 0.64 & \fail & 1.07 & 1.02 & 0.57 & \fail & \fail & \fail \\
\textbf{Ours, released calibration} & 0.82 & 1.60 & 0.89 & \second{0.77} & 0.56 & 0.64 & 0.67 & 0.91 & 1.14 & 0.79 & \second{0.53} & 0.85 & 0.86 & 0.26 \\
\textbf{Ours} & \best{0.45} & \best{0.48} & \best{0.50} & \best{0.35} & 0.46 & \best{0.28} & \best{0.36} & \best{0.30} & \best{0.76} & \best{0.46} & 0.70 & \best{0.47} & \best{0.48} & \best{0.12} \\
\midrule
\multicolumn{14}{@{}l}{\emph{ATE (m), $\SE$ alignment}} \\
VINS-Fusion\,\cite{qin2019vinsfusion} & 13.09 & \second{7.95} & 21.02 & 1.64 & 1.30 & 6.39 & 3.54 & 2.11 & 10.43 & 7.80 & 3.77 & 7.19 & 7.74 &  \\
ORB-SLAM3\,\cite{campos2021orbslam3} & 4.20 & 12.71 & 8.05 & 1.29 & \best{0.24} & 2.05 & 2.05 & \second{1.19} & 3.50 & 2.87 & 1.31 & 3.59 & 3.82 &  \\
OV2SLAM\,\cite{ferrera2021ov2slam} & 4.77 & -- & \second{7.36} & 1.18 & 1.31 & 2.45 & 3.53 & 1.62 & 3.59 & 3.76 & \best{0.66} & -- & -- &  \\
BASALT\,\cite{usenko2020basalt}$^\dagger$ & 3.91 & 107.40 & 10.59 & 1.33 & 1.30 & 2.94 & 2.53 & 1.40 & 3.81 & 3.85 & 1.11 & 12.74 & 13.88 &  \\
DROID-SLAM\,\cite{teed2021droid}$^\dagger$ & 4.57 & 175.83 & 12.36 & 0.81 & \second{0.37} & 2.39 & 1.46 & \fail & 4.37 & 4.43 & 1.12 & \fail & \fail &  \\
\textbf{Ours, released calibration} & \second{2.52} & 9.05 & 7.81 & \second{0.37} & 0.40 & \second{1.80} & \second{1.23} & 1.33 & \second{3.40} & \second{1.97} & 0.89 & \second{2.80} & \second{3.04} &  \\
\textbf{Ours} & \best{1.62} & \best{1.86} & \best{1.77} & \best{0.35} & 0.44 & \best{1.10} & \best{0.74} & \best{0.46} & \best{1.74} & \best{1.08} & \second{0.87} & \best{1.09} & \best{1.17} &  \\
\midrule
\multicolumn{14}{@{}l}{\emph{ATE (m), $\Sim$ alignment}} \\
cuVSLAM\,\cite{korovko2025cuvslam} & -- & -- & -- & -- & -- & -- & -- & -- & -- & -- & -- & 3.00 & -- &  \\
MetricTrail\,\cite{gao2026metrictrail} & 5.21 & 6.33 & 12.62 & \second{0.34} & 0.23 & 2.76 & 1.45 & \second{0.97} & 5.27 & 4.14 & 0.93 & 3.66 & 3.99 &  \\
\textbf{Ours, released calibration} & \second{2.52} & \second{2.10} & \second{7.78} & 0.37 & \best{0.14} & \second{1.79} & \second{1.05} & 1.30 & \second{3.18} & \second{1.95} & \second{0.85} & \second{2.09} & \second{2.27} &  \\
\textbf{Ours} & \best{1.59} & \best{1.06} & \best{1.76} & \best{0.26} & \second{0.18} & \best{1.09} & \best{0.46} & \best{0.44} & \best{1.74} & \best{0.98} & \best{0.69} & \best{0.93} & \best{1.00} &  \\
\bottomrule
\end{tabular*}\\
\noalign{\vskip 3pt}\parbox[t]{7in}{\scriptsize\raggedright \emph{Recalibrated}: calibration refined by the authors of\,\cite{cvisic2021recalib}. \sys uses our own refined calibration (\cref{app:calib}).\strut}
\end{tabular}}%
}
\end{table*}

\paragraph{Datasets.}
We evaluate \sys on four public datasets.
\emph{KITTI odometry}~\cite{geiger2012kitti} contains grayscale stereo images recorded from a car at 10\,Hz. We use sequences 00--10, for which ground truth is available.
\emph{M3ED}~\cite{chaney2023m3ed} provides grayscale stereo images recorded with a quadruped robot in indoor, urban, and forest environments, during the day and at night. We use the legged-robot sequences for which ground truth is public, downsample the images to half resolution, and process every second frame. Results are reported for 16 of the 19 sequences, since the baselines were not run on the remaining three.
\emph{EuRoC}~\cite{burri2016euroc} was recorded with a micro aerial vehicle. We use all 11 sequences and process every second frame, as in the evaluation of DPVO~\cite{teed2023dpvo}.
\emph{TUM-VI}~\cite{schubert2018tumvi} was recorded with a handheld fisheye stereo camera. We use the six room sequences at 20\,Hz, for which ground truth is available over the entire trajectory.

\paragraph{Metrics.}
We report the absolute trajectory error (ATE), computed as the root mean square error of the camera positions after $\SE$ alignment. This metric includes errors in the estimated scale.
For published methods that only report the ATE after $\Sim$ alignment, we compare under the same alignment and state this explicitly.
On KITTI, we additionally report the relative translation error $t_{\text{rel}}$ and the relative rotation error $r_{\text{rel}}$, averaged over segments of 100 to 800\,m according to the official evaluation protocol.
Unless stated otherwise, we run each sequence three times, report the median, and average over all sequences.
We consider a sequence as failed if no trajectory is produced, if the trajectory covers less than 90\,\% of the time during which the camera moves, or if the ATE exceeds 10\,\% of the path length.

\paragraph{Evaluation of odometry.}
We evaluate pure odometry, i.e., the pose of each frame at the time it is processed, without any subsequent refinement.
Unless stated otherwise, all baselines, including those with published results, are used without loop closing, global optimization, or inertial data. For DROID-SLAM, we thus report the front end, i.e., without global BA.
In the result tables, \emph{Ours} denotes \sys. A dagger ($\dagger$) marks baselines that we ran ourselves, a cross (\fail) a failed sequence or a mean that includes one, and a dash (--) a value that is not reported or not applicable. Numbers in parentheses denote the number of sequences. The best result is shown in bold and, among three or more results, the second best is underlined.

\paragraph{Implementation details.}
Except for the comparisons in \cref{tab:abl_layout,tab:abl_graph}, we use the same network weights in all experiments, with 96 patches per frame, a window of 12 frames, and a patch lifetime of 6 (10 on KITTI).
The remaining hyperparameters are set once per dataset (\cref{tab:settings}). The checkpoint, the encoder architecture, and the hyperparameters were selected based on the accuracy on the evaluated sequences of KITTI, M3ED, and EuRoC. On the TUM-VI rooms, only the frame step was selected (\cref{app:settings}).
For KITTI and M3ED, we use our own camera calibration, which on KITTI includes refinements beyond those of~\cite{cvisic2021recalib} (\cref{app:calib}).

\begin{table*}[t]
\centering
\caption{\textbf{Stereo odometry on the legged-robot sequences of M3ED.} The last row gives the mean ATE of \sys over the sequences completed by the respective baseline.}
\label{tab:m3ed}
\fitbox{\textwidth}{\small{\footnotesize\setlength{\tabcolsep}{10pt}%
\begin{tabular}{@{}c@{}}
\begin{tabular*}{7in}{@{}l@{\hspace{4pt}\extracolsep{\fill}}rrrrrrr@{}}
\toprule
Sequence & \shortstack[r]{\strut ~\\\strut \textbf{Ours}} & \shortstack[r]{\strut DROID-SLAM\\\strut \cite{teed2021droid}$^\dagger$} & \shortstack[r]{\strut VINS-Fusion\\\strut \cite{qin2019vinsfusion}$^\dagger$} & \shortstack[r]{\strut BASALT\\\strut \cite{usenko2020basalt}$^\dagger$} & \shortstack[r]{\strut AirSLAM\\\strut \cite{xu2025airslam}$^\dagger$} & \shortstack[r]{\strut ORB-SLAM3\\\strut \cite{campos2021orbslam3}$^\dagger$} & \shortstack[r]{\strut cuVSLAM\\\strut \cite{korovko2025cuvslam}$^\dagger$} \\
\midrule
building loop & \second{0.100} & 0.114 & 3.111 & 6.662 & \best{0.074} & 0.371 & 0.314 \\
obstacles & \best{0.102} & \second{0.291} & 2.782 & \fail & 2.426 & \fail & 3.256 \\
stairs & \best{0.041} & \second{0.099} & \fail & 3.449 & 0.319 & 1.322 & 0.762 \\
stairwell & \second{0.267} & \best{0.258} & \fail & \fail & 2.449 & \fail & \fail \\
forest easy 1 & \best{0.050} & 0.106 & 0.140 & 0.394 & \second{0.084} & \fail & 0.153 \\
forest easy 2 & \best{0.056} & 0.274 & 0.249 & 3.482 & \second{0.240} & \fail & 0.285 \\
forest hard & \second{0.096} & \best{0.076} & 1.545 & \fail & 0.113 & 0.333 & 4.049 \\
forest road 1 & \second{0.288} & 0.446 & 0.876 & 0.638 & \best{0.278} & 0.408 & 0.413 \\
day art plaza loop & \second{0.297} & \best{0.291} & \fail & 2.629 & 1.192 & 0.497 & 1.852 \\
day penno short loop & \best{0.323} & \second{0.680} & 2.268 & 8.729 & 1.132 & 0.706 & 1.159 \\
day rocky steps & \best{0.208} & \second{0.706} & 0.966 & 0.830 & 0.949 & 2.959 & 1.472 \\
day skatepark 1 & \best{0.055} & 0.110 & 2.143 & \fail & 0.329 & \second{0.099} & 0.220 \\
day skatepark 2 & \best{0.058} & 1.771 & 0.899 & 1.874 & 0.784 & \second{0.232} & 0.363 \\
day srt green loop & \second{0.128} & 0.152 & 0.409 & 4.820 & \best{0.094} & 0.187 & 0.193 \\
night penno plaza lights & \best{0.110} & \second{0.353} & \fail & \fail & 4.017 & \fail & 1.268 \\
night penno short loop & \second{0.484} & \best{0.457} & 4.305 & \fail & 10.491 & \fail & 2.218 \\
\midrule
Mean over 16 sequences & \best{0.166} & \second{0.386} & \fail & \fail & 1.561 & \fail & \fail \\
Completed sequences (of 16) & 16 & 16 & 12 & 10 & 16 & 10 & 15 \\
Mean over completed sequences & 0.166 & 0.386 & 1.641 & 3.351 & 1.561 & 0.711 & 1.198 \\
Median over completed sequences & 0.106 & 0.282 & 1.256 & 3.039 & 0.557 & 0.389 & 0.762 \\
Ours, mean over the same sequences & 0.166 & 0.166 & 0.162 & 0.155 & 0.166 & 0.159 & 0.160 \\
\bottomrule
\end{tabular*}\\
\noalign{\vskip 3pt}\parbox[t]{7in}{\scriptsize\raggedright ATE in m after $\SE$ alignment.\strut}
\end{tabular}}%
}
\end{table*}

\subsection{Results on KITTI}

\begin{figure}[t]
\centering
\includegraphics[width=\columnwidth]{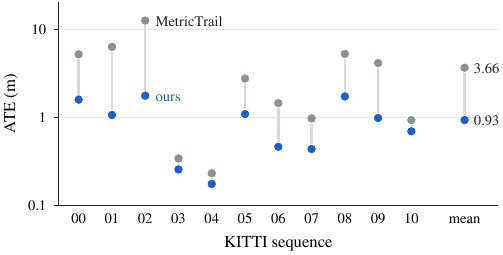}
\caption{\textbf{Comparison with MetricTrail on KITTI.} ATE after $\Sim$ alignment on a logarithmic scale. The results of MetricTrail are taken from the original paper. \sys achieves a lower error on all sequences, by a factor between 1.3 and 7.2.}
\label{fig:kitti_bars}
\end{figure}

\Cref{tab:kitti} compares \sys with other stereo odometry methods.
After $\SE$ alignment, \sys achieves a mean ATE of 1.09\,m, compared to 3.59\,m for ORB-SLAM3, which uses the released calibration.
BASALT without IMU and the front end of DROID-SLAM have large errors on the highway sequence 01.

MetricTrail is the most closely related system, since it also extends DPVO with one stereo edge per patch. As it reports the ATE after $\Sim$ alignment, we compare under the same alignment.
\sys achieves a mean ATE of 0.93\,m, compared to 3.66\,m for MetricTrail and 3.00\,m for the classical cuVSLAM, and outperforms MetricTrail on all 11 sequences (\cref{fig:kitti_bars}).
The compared systems also differ in the network, the calibration, and the image resolution (\cref{app:baselines}).
In particular, calibration has a considerable influence on KITTI: for SOFT2, recalibration alone reduces the mean $t_{\text{rel}}$ over ten sequences from 0.71 to 0.50\,\%~\cite{cvisic2021recalib}. We therefore also report \sys with the released calibration, as used by MetricTrail, in \cref{tab:kitti}. In this case, \sys achieves a mean ATE of 2.09\,m and a lower error than MetricTrail on 9 of the 11 sequences.

In terms of $t_{\text{rel}}$, we compare with the recalibrated results reported by Cvi\v{s}i\'c \etal~\cite{cvisic2021recalib}. Over the ten sequences reported there, \sys achieves a mean of 0.48\,\%, compared to 0.50\,\% for SOFT2 and 0.63\,\% for ORB-SLAM2 without loop closing. \sys and SOFT2 thus perform on par, with \sys obtaining a lower error on six of the ten sequences.
Averaged over all segments, as in the official benchmark, the error of \sys is 0.505\,\% on all 11 sequences, while cuVSLAM reports 0.85\,\% with loop closing~\cite{korovko2025cuvslam}. The rotation errors are given in \cref{tab:kitti_rot}.
Among learned stereo methods, SFVO~\cite{zhang2026sfvo} reports an ATE of 9.83\,m on sequence 09 and 2.84\,m on sequence 10 after $\SE$ alignment, compared to 1.08 and 0.87\,m for \sys.

On the hidden test sequences 11--21, however, SOFT2 achieves a lower error of 0.53\,\%, compared to 0.63\,\% for our submission, which averages nine runs of an extended version of \sys that includes loop closing (\cref{app:calib}).
Finally, the ground truth of KITTI has been shown to be inconsistent by up to several meters at revisited locations of sequences 00, 02, and 09~\cite{huai2026revisit}, so small differences in ATE on these sequences should be interpreted with care.

\subsection{Results on M3ED}

M3ED is particularly challenging due to the motion of the legged robot, which causes strong camera shake, and due to stairs, dense vegetation, and night scenes.
Since we are not aware of published results for frame-based stereo odometry on these sequences, we ran all baselines ourselves. The results are shown in \cref{tab:m3ed}.
\sys completes all 16 evaluated sequences with a mean ATE of 0.166\,m and a median of 0.106\,m.
The front end of DROID-SLAM also completes these sequences, with a mean of 0.386\,m and a median of 0.282\,m. \sys achieves a lower error on 12 of the 16 sequences, and DROID-SLAM on the other four. DROID-SLAM operates at a lower image resolution and interpolates the poses of non-keyframes after the sequence has been processed (\cref{app:baselines}).
ORB-SLAM3 without loop closing and cuVSLAM complete 10 and 15 sequences, with median errors of 0.39 and 0.76\,m, respectively. AirSLAM completes all sequences with a mean error of 1.56\,m and a median of 0.56\,m. VINS-Fusion and BASALT complete 12 and 10 sequences, with median errors of 1.26 and 3.04\,m. AirSLAM, VINS-Fusion, and BASALT are typically used with an IMU, which we do not provide in this comparison.
\Cref{tab:m3ed_detail} additionally reports the variation between runs, the scale error, and the relative pose error over one second for \sys and DROID-SLAM.

\begin{table}[t]
\centering
\caption{\textbf{Stereo odometry on EuRoC and the TUM-VI rooms.} Mean ATE over all sequences. Results per sequence are given in \cref{tab:euroc,tab:tumvi}.}
\label{tab:sets}
\fitbox{\columnwidth}{\small{\footnotesize\setlength{\tabcolsep}{2.5pt}%
\begin{tabular}{@{}c@{}}
\begin{tabular*}{3.35in}{@{}l@{\hspace{4pt}\extracolsep{\fill}}rrr@{}}
\toprule
& \multicolumn{2}{c}{EuRoC} & TUM-VI \\ \cmidrule(lr){2-3}\cmidrule(l){4-4} Method & all (11) & w/o V203 (10) & rooms (6) \\
\midrule
VINS-Fusion\,\cite{qin2019vinsfusion} & \fail & \fail & -- \\
MAC-VO\,\cite{qiu2025macvo} & 1.10 & 1.083 & -- \\
SVO\,\cite{forster2017svo} & 0.159 & 0.096 & -- \\
BASALT\,\cite{usenko2020basalt}$^\dagger$ & \fail & 0.417 & 0.180\rlap{$^\S$} \\
ORB-SLAM3\,\cite{campos2021orbslam3} & -- & -- & 0.086\rlap{$^\S$} \\
DROID-SLAM\,\cite{teed2021droid} & \second{0.080} & \second{0.077} & 0.099\rlap{$^\dagger$} \\
DVI-SLAM\,\cite{peng2024dvislam} & \best{0.066} & \best{0.064} & -- \\
\textbf{Ours} & 0.086 & 0.083 & \best{0.067} \\
\midrule
\multicolumn{4}{@{}l}{\emph{$\Sim$ alignment}} \\
cuVSLAM\,\cite{korovko2025cuvslam} & -- & 0.13 & -- \\
\textbf{Ours} & 0.085 & \best{0.082} & 0.067 \\
\bottomrule
\end{tabular*}\\
\noalign{\vskip 3pt}\parbox[t]{3.35in}{\scriptsize\raggedright Mean ATE in m after $\SE$ alignment unless stated otherwise. $^\S$\,Published results on compressed video, not ranked.\strut}
\end{tabular}}%
}
\end{table}

\subsection{Results on EuRoC and TUM-VI}

The mean errors on EuRoC and TUM-VI are summarized in \cref{tab:sets}.
On EuRoC, \sys completes all sequences with a mean ATE of 0.086\,m.
The dense recurrent systems achieve a higher accuracy, with 0.066\,m for DVI-SLAM and 0.080\,m for DROID-SLAM without global BA, as retrained by the authors of DVI-SLAM. These systems estimate dense correspondences on the entire feature map, whereas \sys tracks only 96 patches per frame. For DVI-SLAM, the authors report 20 frames per second for VO or VIO on EuRoC with a desktop GPU, compared to 40 frames per second for \sys on the embedded AGX Orin (\cref{tab:speed}).
Since we compare odometry only, the results of DROID-SLAM with global BA (0.024\,m after $\Sim$ alignment) and of ORB-SLAM3 with loop closing are not listed.

On the TUM-VI rooms, \sys achieves a mean ATE of 0.067\,m, compared to 0.099\,m for the front end of DROID-SLAM, which we ran on the same images.
To the best of our knowledge, other stereo odometry results for these sequences have only been published for strongly compressed video~\cite{hilscher2026voca}, with 0.086\,m for ORB-SLAM3 without loop closing and 0.180\,m for BASALT without IMU. Since compression makes the task more difficult, these values are not directly comparable to ours and are listed separately in \cref{tab:tumvi}.
We rectify the fisheye images to a pinhole model with a field of view of at most $90^\circ$ per axis.

\subsection{Metric Scale}
We define the scale error as the absolute deviation of the scale factor of the $\Sim$ alignment from one and average it over all sequences of a dataset. \sys has a mean scale error of 0.18\,\% on KITTI, 0.59\,\% on M3ED, 0.46\,\% on EuRoC, and 0.56\,\% on the TUM-VI rooms, with a maximum of 4.0\,\% on the stairwell sequence of M3ED.
For comparison, the front end of DROID-SLAM has a mean scale error of 2.7\,\% on M3ED. Since this value is dominated by a single sequence with an error of 18\,\%, we also compare the medians, which are 1.7\,\% for DROID-SLAM and 0.4\,\% for \sys.

\begin{table}[t]
\centering
\caption{\textbf{Effect of the stereo training.} Both variants use one stereo edge per patch and the same number of edges.}
\label{tab:abl_layout}
\fitbox{\columnwidth}{\small{\footnotesize\setlength{\tabcolsep}{3.2pt}%
\begin{tabular}{@{}c@{}}
\begin{tabular*}{3.35in}{@{}l@{\hspace{4pt}\extracolsep{\fill}}lrrrr@{}}
\toprule
& & \multicolumn{3}{c}{ATE (m)} & $t_\mathrm{rel}$ (\%) \\ \cmidrule(lr){3-5}\cmidrule(l){6-6} Stereo edge & Lookup & \shortstack{\strut M3ED\\\strut (16)} & \shortstack{\strut EuRoC\\\strut (11)} & \shortstack{\strut TUM-VI\\\strut (6)} & \shortstack{\strut KITTI\\\strut (11)} \\
\midrule
W/o stereo training & 2-D & 0.189 & 0.087 & \best{0.062} & 0.521 \\
\textbf{Ours} & epipolar & \best{0.166} & \best{0.086} & 0.067 & \best{0.505} \\
\bottomrule
\end{tabular*}\\
\noalign{\vskip 3pt}\parbox[t]{3.35in}{\scriptsize\raggedright Lookup: correlation used for the stereo edge. KITTI: average over all segments.\strut}
\end{tabular}}%
}
\end{table}

\section{Ablation Study}
\label{sec:ablation}

We evaluate the effect of the stereo training in \cref{tab:abl_layout}.
As a baseline, we use the stereo edge without stereo training. The update operator and the image encoder use the DPVO weights, which were trained on monocular video. Since these weights do not include an epipolar correlation encoder, the stereo edge uses the same $7{\times}7$ correlation window as the temporal edges.
This baseline is similar to MetricTrail, which additionally fine-tunes the operator on five monocular datasets and adds adapters to a frozen image backbone.
Both variants use the same patch graph, implementation, hyperparameters, and calibration.
The largest improvements are obtained on difficult sequences on which the baseline has a large error: the stereo training reduces the ATE from 0.63 to 0.06\,m on \emph{day skatepark 2} of M3ED and from 3.21 to 1.86\,m on the highway sequence 01 of KITTI. On the remaining sequences, both variants achieve similar accuracy.

\section{Runtime Analysis}
\label{sec:runtime}

\begin{table}[t]
\centering
\caption{\textbf{Runtime of \sys and other systems.} Our runtime is measured on EuRoC, and the runtimes of all other systems are those reported by the respective authors.}
\label{tab:speed}
\fitbox{\columnwidth}{\small{\footnotesize\setlength{\tabcolsep}{2.5pt}%
\begin{tabular}{@{}c@{}}
\begin{tabular*}{3.35in}{@{}l@{\hspace{4pt}\extracolsep{\fill}}lrrrr@{}}
\toprule
Method & Device & fps & \shortstack{\strut ms per\\\strut frame} & \shortstack{\strut Memory\\\strut (GB)} & \shortstack{\strut Power\\\strut (W)} \\
\midrule
\textbf{Ours, stereo} & AGX Orin & 40.5 & 24.7 & 0.8 & 42 \\
\midrule
AirSLAM, stereo+IMU\,\cite{xu2025airslam} & AGX Orin & 40.3 & 24.8 & 1.0 & -- \\
PokeVIO, mono+IMU\,\cite{yin2026pokevio}$^\ast$ & AGX Orin & 16.0 & 62.4 & -- & 37 \\
cuVSLAM, stereo\,\cite{korovko2025cuvslam}$^\P$ & AGX Orin & -- & 1.8 & -- & -- \\
Stereo-DEVO, events\,\cite{zhong2025stereodevo} & Orin NX & 1.1 & 945.8 & -- & -- \\
DPVO, mono\,\cite{teed2023dpvo} & RTX 3090 & 60.0 & 16.7 & 4.9 & -- \\
DVI-SLAM, VO/VIO\,\cite{peng2024dvislam} & RTX 3090 & 20.0 & 50.0 & 8.0 & -- \\
Stereo-DEVO, events\,\cite{zhong2025stereodevo} & RTX 3090 & 15.9 & 62.7 & -- & -- \\
MetricTrail, mono\,\cite{gao2026metrictrail} & A100 & 12.7 & 78.7 & 3.2 & -- \\
\bottomrule
\end{tabular*}\\
\noalign{\vskip 3pt}\parbox[t]{3.35in}{\scriptsize\raggedright AirSLAM w/o loop closing, Stereo-DEVO w/o event preprocessing. $^\ast$\,Median time; power computed from the energy per frame. $^\P$\,Tracking call only.\strut}
\end{tabular}}%
}
\end{table}

\paragraph{Setup.}
We measure the runtime of the complete odometry on a Jetson AGX Orin in the highest power mode with fixed clock rates, using the image resolution and patch lifetime of \cref{sec:exp}.

\paragraph{Runtime per frame.}
On EuRoC, \sys requires 24.7\,ms per frame on average, which corresponds to 40 frames per second, twice the frame rate of the camera. The runtimes on M3ED and TUM-VI are similar. On KITTI, where the images are larger and the patch lifetime is longer, \sys achieves 25 frames per second at an input rate of 10\,Hz. It therefore runs in real time on all four datasets and requires at most 1.2\,GB of GPU memory.
Even at the full camera rates of EuRoC and M3ED (20 and 25\,Hz), the runtime per frame is below the frame interval, so processing every second frame is not required for real-time operation.
Since most frames require only a single iteration, the 95th percentile is at most 1.7\,ms above the mean.
The update operator accounts for the largest part of the runtime. The results for each dataset and the runtime of the individual components are given in \cref{app:graphsize}.

\paragraph{Comparison with other systems.}
\Cref{tab:speed} compares our runtime with those reported for other systems.
On the same device, the classical cuVSLAM is considerably faster, with 1.8\,ms per tracking call, and AirSLAM, which combines learned features with a classical back end, achieves 40 frames per second without loop closing.
Among the systems based on DPVO, PokeVIO reports 62.4\,ms per frame on an AGX Orin for monocular-inertial odometry, which is more than twice the runtime of our stereo odometry. Stereo-DEVO reports 63\,ms per tracking step on a desktop computer and 946\,ms on the smaller Orin NX, and MetricTrail reports 12.7 frames per second on an NVIDIA A100 for monocular input.
Since these values were obtained with different sensors, resolutions, and devices, they only allow for a rough comparison.

\paragraph{Scaling with the graph size.}
As shown in \cref{fig:scaling} for 13 configurations, the mean runtime per frame increases linearly with the number of edges. These runtimes were measured with an extended version of \sys that includes loop closing.

\begin{table}[t]
\centering
\caption{\textbf{Comparison of the edge lists of DPVO and the proposed fixed-shape patch graph.} Both use the same weights and the same graph size with $M$ patches per frame, a window of $N$ frames, and a patch lifetime of $A$.}
\label{tab:abl_graph}
\fitbox{\columnwidth}{\small{\footnotesize\setlength{\tabcolsep}{2.6pt}%
\begin{tabular}{@{}c@{}}
\begin{tabular*}{3.35in}{@{}l@{\hspace{4pt}\extracolsep{\fill}}lrrrr@{}}
\toprule
Implementation & $M$ / $N$ / $A$ & \shortstack{\strut Edges /\\\strut iter.} & \shortstack{\strut ATE\\\strut (m)} & \shortstack{\strut ms per\\\strut frame} & \shortstack{\strut Memory\\\strut (GB)} \\
\midrule
DPVO, edge lists\,\cite{teed2023dpvo}$^\dagger$ & 96 / 22 / 13 & 47{,}712 & 0.101 & 40.9 & 4.8 \\
\textbf{Array (ours)} & 96 / 22 / 13 & 52{,}800 & \best{0.098} & \best{9.7} & \best{2.1} \\
\midrule
DPVO, edge lists\,\cite{teed2023dpvo}$^\dagger$ & 96 / 12 / 6 & 12{,}288 & 0.229 & 32.5 & 1.5 \\
\textbf{Array (ours)} & 96 / 12 / 6 & 12{,}672 & \best{0.227} & \best{3.2} & \best{1.1} \\
\bottomrule
\end{tabular*}\\
\noalign{\vskip 3pt}\parbox[t]{3.35in}{\scriptsize\raggedright Monocular EuRoC, $\Sim$ alignment, five runs per sequence. Runtime on an RTX 6000 Ada. Edges of DPVO: upper bound.\strut}
\end{tabular}}%
}
\end{table}

\paragraph{Comparison with edge lists.}
In \cref{tab:abl_graph}, we compare the original implementation of DPVO with ours in a monocular setting. Both use the DPVO weights and are evaluated with the default graph size of DPVO and with ours.
With the default graph size of DPVO, both implementations achieve a similar accuracy on EuRoC, with an ATE of 0.101\,m for DPVO and 0.098\,m for ours after $\Sim$ alignment, compared to 0.105\,m reported by the authors of DPVO. With our smaller graph size, the errors of both increase to a similar extent, to 0.229 and 0.227\,m.
We measure the runtime of both implementations on three sequences, using a workstation with an NVIDIA RTX 6000 Ada and an Intel Xeon E5-2620 v4, and exclude the first 100 frames of each sequence. With the default graph size of DPVO, our implementation requires 9.7\,ms per frame and 2.1\,GB of GPU memory, compared to 40.9\,ms and 4.8\,GB for DPVO. With our graph size, it requires 3.2\,ms and 1.1\,GB, compared to 32.5\,ms and 1.5\,GB. The comparison covers the complete implementations, so that the difference cannot be attributed to the graph alone. The authors of DPVO report 16.7\,ms per frame on an RTX 3090 (\cref{tab:speed}).
\FloatBarrier
\section{Limitations}
\label{sec:limits}

\paragraph{Calibration.}
Since the stereo edge only considers the epipolar line, vertical rectification errors cannot be detected, while horizontal errors directly affect the estimated depth. This effect is most pronounced in driving scenarios, where most points are distant and small disparity errors lead to large depth errors.
Estimating the stereo yaw compensates for small horizontal errors, but the estimate may also absorb scene-dependent matching errors. We therefore enable it per dataset (\cref{app:settings}). It cannot compensate for an incorrect baseline, which scales the entire trajectory.

\paragraph{Model selection.}
The network checkpoint, the encoder architecture, and the hyperparameters were selected based on the tracking accuracy on the evaluated sequences of EuRoC, M3ED, and KITTI. The results on these datasets are therefore not independent of the selection.

\paragraph{Drift.}
As an odometry method, \sys accumulates drift over the trajectory, even when previously visited places are observed again. Furthermore, we do not use a marginalization prior, so the information of past frames is discarded when they leave the sliding window.

\section{Conclusion}

We presented \sys, a stereo visual odometry system that extends sparse patch-based tracking with a single learned stereo edge per patch.
The stereo edge connects each patch to the right image of the same stereo pair. Its correlation along the epipolar line is processed by a dedicated encoder, and it is aggregated with the temporal edges in the recurrent update operator. In the bundle adjustment, through which the network is trained, it provides a direct depth measurement.
With one network trained only on synthetic images, \sys achieves a mean scale error below 0.6\,\% on data from a car, a legged robot, an aerial vehicle, and a handheld rig.
The proposed patch graph keeps all tensor shapes constant, which results in a predictable cost per iteration and enables real-time operation on an embedded computer.

\section*{Acknowledgment}
We thank {\"O}nder Tuzcuo{\u{g}}lu and Haktan Yal{\c{c}}{\i}n for fruitful discussions. We also thank ASELSAN, particularly Hamza Et{\c{c}}iba{\c{s}}{\i} and Yolda{\c{s}} Ataseven, for their support, and our colleagues at OGAM, especially Volkan Okbay and Atakan Durmaz, for their help.
AI tools were used to assist with writing the text and preparing the figures. The authors take full responsibility for the content.
\bibliographystyle{IEEEtranN}
\bibliography{refs}
\appendices
\section{Implementation Details}
\label{app:settings}

\paragraph{Hyperparameters.}
\Cref{tab:settings} lists the hyperparameters that differ between datasets. Their selection is described in \cref{sec:protocol}.
On the TUM-VI rooms, we use the hyperparameters of EuRoC with the calibration of TUM-VI and process every frame.

\begin{table}[!ht]
\centering
\caption{\textbf{Dataset-specific hyperparameters.} Input resolution, frame step, patch lifetime $\life$, stereo yaw estimation, motion model for new poses, and maximum of the random initial inverse depth at the beginning of a sequence (1/m).}
\label{tab:settings}
\footnotesize
\begin{tabular}{@{}lcccccc@{}}
\toprule
 & input & step & $\life$ & yaw & motion model & max.\ $\idepth$ \\
\midrule
KITTI  & full & 1 & 10 & on & const.\ velocity & 0.1 \\
M3ED   & half & 2 & 6 & on & const.\ pose & 1 \\
EuRoC  & full & 2 & 6 & off & const.\ pose & 1 \\
TUM-VI & full & 1 & 6 & off & const.\ pose & 1 \\
\bottomrule
\end{tabular}
\end{table}

\subsection{Bundle Adjustment and Yaw Estimation}
\label{app:ba}
The constants of the odometry are listed in \cref{tab:constants}. For a window of 12 frames, the six most recent poses are optimized, so that the reduced system has size $36{\times}36$.
Matching features have 128 channels, and context features and hidden states have 384 channels. The correlation features of an edge comprise $7\cdot7\cdot9\cdot2=882$ values, of which $7\cdot9\cdot2=126$ are nonzero for the stereo edge. With a patch lifetime of 6, the mask excludes 30 of the 132 combinations of frame and offset.

Poses and patches are stored for $\nwin+2\life-1$ frames and feature maps for $\nwin+\life$ frames. For images of $640{\times}400$ pixels, the feature maps of both cameras require 157\,MB at 16-bit precision.
Of the 13,824 edges processed per iteration, 10,944 are valid. With the patch lifetime of 10 used on KITTI, these numbers increase to 23,040 and 14,400.

We specify the stereo yaw by the pixel displacement it causes at the image center.
The threshold on $\Delta\bm{\xi}^\top\mathbf{S}\,\Delta\bm{\xi}$ for additional iterations (\cref{sec:keyframes}) is set to the number of pose variables.

\begin{table}[!ht]
\centering
\caption{\textbf{Constants of the odometry}, identical for all datasets. One feature pixel corresponds to four image pixels.}
\label{tab:constants}
\footnotesize
\begin{tabular}{@{}l@{\hspace{8pt}}l@{}}
\toprule
Minimum normalized depth in source and target camera & 0.1 \\
Maximum residual & 128 feature px \\
Maximum distance of the projection from the image & 64 feature px \\
Damping $\varepsilon_\idepth$, $\varepsilon_\xi$ & $10^{-4}$, $10^{-4}$ \\
Absolute damping of the pose update & 1 \\
Minimum inverse depth & $10^{-4}$\,m$^{-1}$ \\
Inverse depth is reset to 1\,m$^{-1}$ above & 20\,m$^{-1}$ \\
\midrule
Additional iteration if mean correction exceeds & 0.5 feature px \\
No additional iteration if $\Delta\bm{\xi}^\top\mathbf{S}\,\Delta\bm{\xi}$ is below & 36 \\
Iterations during initialization & 12 \\
Frames used for the initial median depth & 5 \\
Keyframe is removed if mean flow is below & 20 feature px \\
\midrule
Initial standard deviation of the yaw prior & 0.5 image px \\
Random walk of the yaw $q$ per frame & 0.005 image px \\
Information factor of the yaw prior $\alpha$ & $1/12$ \\
\bottomrule
\end{tabular}
\end{table}

\subsection{Initialization and Keyframes}
\label{app:keyframes}
\paragraph{Initialization of new frames.}
We divide the left image into a grid of at least $\npat$ cells and sample one patch at a random position in each of $\npat$ different cells. Compared to uniform random sampling, this avoids clusters of patches.
The inverse depth of new patches is initialized with the median inverse depth of the patches in the most recent frames, or randomly at the beginning of a sequence, and is subsequently corrected by the stereo edge from the first iteration on.
The pose of a new frame is initialized with the previous pose. On KITTI, where the vehicle motion is fast and smooth, we use a constant-velocity model instead.

\paragraph{Keyframe selection.}
Following DPVO, we test the fourth most recent frame for removal after the last iteration. If the mean patch flow between its two neighboring frames is below a threshold, the frame is removed. Otherwise, the oldest frame of the window is removed.
The flow is computed as the average of the full optical flow and the flow induced by translation only.
When the tested frame is removed, the subsequent frames are shifted by one position, and the hidden states are shifted accordingly along the axes of the source frame and the temporal offset. New entries are initialized with zeros.
For patches of earlier frames, the hidden state of the edge to the removed frame is passed on to the edge to the next frame.

\subsection{Network Architecture}
\label{app:network}
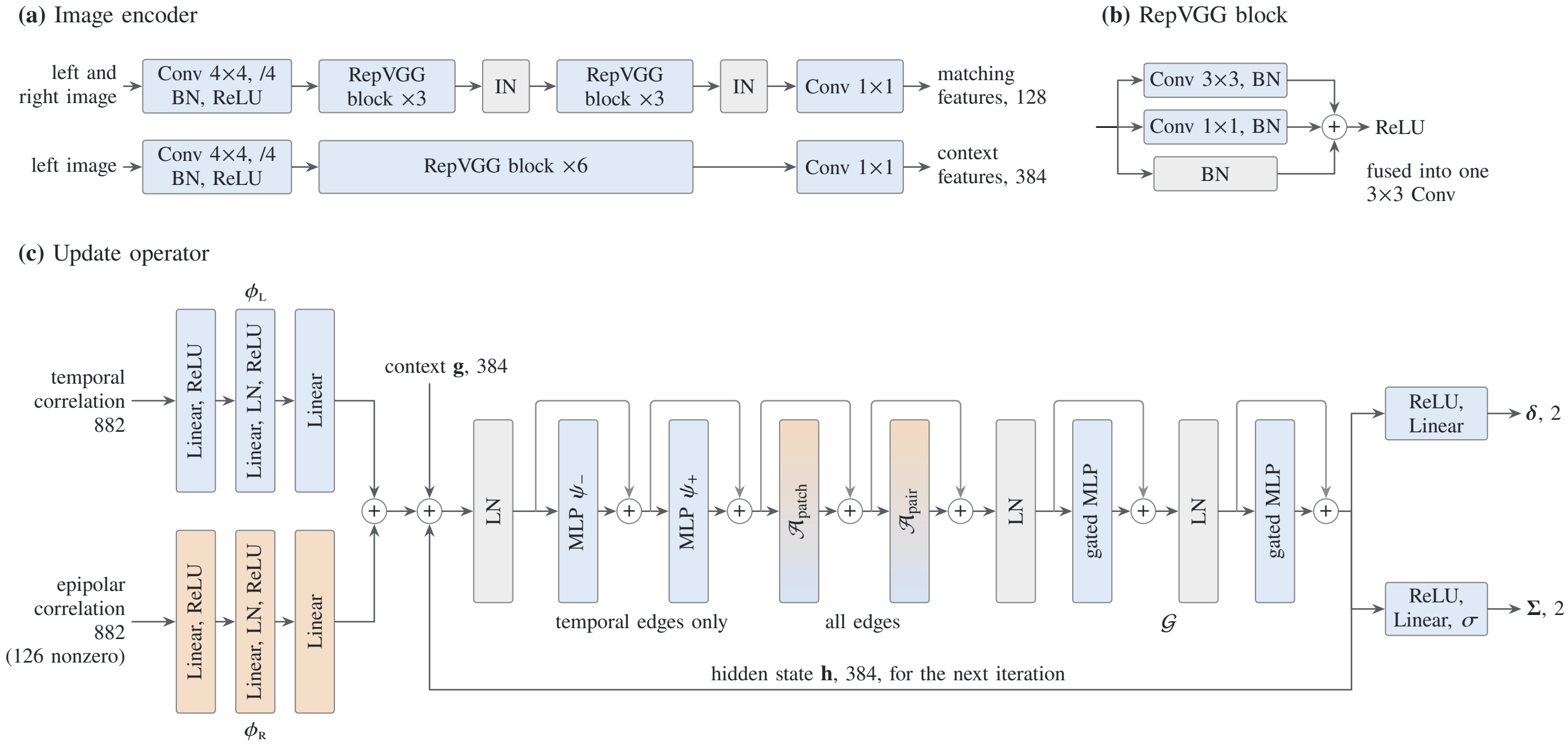
\begin{figure*}[t]
\centering
\fitbox{\textwidth}{\begin{tikzpicture}[x=1cm, y=1cm, font=\scriptsize,
  bx/.style={draw=cLine, line width=.4pt, rounded corners=1pt, fill=white, align=center, inner sep=2pt, minimum height=.62cm},
  conv/.style={bx, fill=cOurs!14}, nrm/.style={bx, fill=black!7}, st/.style={bx, fill=cStereo!26},
  sl/.style={rotate=90, minimum width=2.15cm, minimum height=.46cm}, tl/.style={anchor=base west, inner sep=0pt, font=\footnotesize},
  add/.style={circle, draw=cLine, fill=white, line width=.4pt, inner sep=0pt, minimum size=2.9mm}, res/.style={flow, rounded corners=1.5pt, draw=black!45}]
  \node[tl] at (0,7.0) {\textbf{(a)} Image encoder};
  \foreach \y/\n in {6.25/m, 5.3/c} {
    \node[conv, minimum width=1.75cm] (\n0) at (2.35,\y) {Conv $4{\times}4$, /4\\BN, ReLU};
  }
  \node[anchor=east, align=right, inner sep=2pt] (im) at (1.25,6.25) {left and\\right image}; \node[anchor=east, align=right, inner sep=2pt] (ic) at (1.25,5.3) {left image};
  \node[conv, minimum width=1.6cm] (m1) at (4.35,6.25) {RepVGG\\block $\times3$}; \node[nrm, minimum width=.55cm] (m2) at (5.75,6.25) {IN};
  \node[conv, minimum width=1.6cm] (m3) at (7.15,6.25) {RepVGG\\block $\times3$}; \node[nrm, minimum width=.55cm] (m4) at (8.55,6.25) {IN};
  \node[conv, minimum width=1.25cm] (m5) at (9.8,6.25) {Conv $1{\times}1$};
  \node[conv, minimum width=4.4cm] (c1) at (5.75,5.3) {RepVGG block $\times6$}; \node[conv, minimum width=1.25cm] (c5) at (9.8,5.3) {Conv $1{\times}1$};
  \draw[flow] (im) -- (m0); \draw[flow] (m0) -- (m1); \draw[flow] (m1) -- (m2); \draw[flow] (m2) -- (m3); \draw[flow] (m3) -- (m4); \draw[flow] (m4) -- (m5);
  \draw[flow] (ic) -- (c0); \draw[flow] (c0) -- (c1); \draw[flow] (c1) -- (c5);
  \draw[flow] (m5) -- ++(.95,0) node[anchor=west, inner sep=2pt, align=left] {matching\\features, 128}; \draw[flow] (c5) -- ++(.95,0) node[anchor=west, inner sep=2pt, align=left] {context\\features, 384};
  \begin{scope}[shift={(12.75,0)}]
    \node[tl] at (0,7.0) {\textbf{(b)} RepVGG block};
    \node[conv, minimum width=1.45cm, minimum height=.4cm] (r1) at (1.35,6.32) {Conv $3{\times}3$, BN}; \node[conv, minimum width=1.45cm, minimum height=.4cm] (r2) at (1.35,5.77) {Conv $1{\times}1$, BN}; \node[nrm, minimum width=1.45cm, minimum height=.4cm] (r3) at (1.35,5.22) {BN};
    \node[add] (rp) at (2.75,5.77) {$+$};
    \draw[line width=.5pt] (-.05,5.77) -- (.2,5.77); \draw[flow] (.2,5.77) |- (r1.west); \draw[flow] (.2,5.77) -- (r2.west); \draw[flow] (.2,5.77) |- (r3.west);
    \draw[flow] (r1.east) -| (rp); \draw[flow] (r2) -- (rp); \draw[flow] (r3.east) -| (rp); \draw[flow] (rp) -- ++(.42,0) node[anchor=west, inner sep=1.5pt] {ReLU};
    \node[anchor=west, align=left, inner sep=0pt] at (3.12,5.12) {fused into one\\$3{\times}3$ Conv};
  \end{scope}
  \node[tl] at (0,4.2) {\textbf{(c)} Update operator};
  \foreach \y/\s/\t in {2.55/conv/l, -.05/st/r} {
    \node[\s, sl] (\t1) at (2.1,\y) {Linear, ReLU}; \node[\s, sl] (\t2) at (2.8,\y) {Linear, LN, ReLU}; \node[\s, sl] (\t3) at (3.5,\y) {Linear};
    \draw[flow] (1.35,\y) -- (\t1.north); \draw[flow] (\t1.south) -- (\t2.north); \draw[flow] (\t2.south) -- (\t3.north);
  }
  \node[anchor=east, align=right, inner sep=2pt] at (1.35,2.55) {temporal\\correlation\\882}; \node[anchor=east, align=right, inner sep=2pt] at (1.35,-.05) {epipolar\\correlation\\882\\(126 nonzero)};
  \node[inner sep=1.5pt, anchor=south] at (2.8,3.65) {$\phi_\lt$}; \node[inner sep=2pt, anchor=north] at (2.8,-1.15) {$\phi_\rt$};
  \def\ym{1.25}
  \node[add] (s0) at (4.2,\ym) {$+$}; \draw[flow] (l3.south) -| (s0); \draw[flow] (r3.south) -| (s0);
  \node[add] (s1) at (4.85,\ym) {$+$}; \draw[flow] (s0) -- (s1); \node[anchor=south, inner sep=2pt] (g) at (5.05,2.75) {context $\ctx$, 384}; \draw[flow] (4.85,2.75) -- (s1);
  \node[nrm, sl] (n0) at (5.6,\ym) {LN};
  \node[conv, sl] (p1) at (6.6,\ym) {MLP $\psi_-$}; \node[conv, sl] (p2) at (7.9,\ym) {MLP $\psi_+$};
  \node[st, sl, shade, left color=cStereo!30, right color=cOurs!18, shading angle=0] (a1) at (9.2,\ym) {$\mathcal{A}_{\text{patch}}$}; \node[st, sl, shade, left color=cStereo!30, right color=cOurs!18, shading angle=0] (a2) at (10.5,\ym) {$\mathcal{A}_{\text{pair}}$};
  \node[nrm, sl] (n1) at (11.75,\ym) {LN}; \node[conv, sl] (g1) at (12.65,\ym) {gated MLP}; \node[nrm, sl] (n2) at (13.9,\ym) {LN}; \node[conv, sl] (g2) at (14.8,\ym) {gated MLP};
  \foreach \n/\x in {p1/7.2, p2/8.5, a1/9.8, a2/11.1, g1/13.25, g2/15.4} { \node[add] (\n p) at (\x,\ym) {$+$}; \draw[flow] (\n.south) -- (\n p); }
  \draw[flow] (s1) -- (n0.north); \draw[flow] (n0.south) -- (p1.north); \draw[flow] (p1p) -- (p2.north); \draw[flow] (p2p) -- (a1.north); \draw[flow] (a1p) -- (a2.north); \draw[flow] (a2p) -- (n1.north);
  \draw[flow] (n1.south) -- (g1.north); \draw[flow] (g1p) -- (n2.north); \draw[flow] (n2.south) -- (g2.north);
  \foreach \n/\a in {p1/6.1, p2/7.45, a1/8.75, a2/10.05, g1/12.2, g2/14.35} { \draw[res] (\a,\ym) -- (\a,2.55) -| (\n p); }
  \node[anchor=north, inner sep=2pt] at (7.35,.12) {temporal edges only}; \node[anchor=north, inner sep=2pt] at (9.95,.12) {all edges}; \node[anchor=north, inner sep=2pt] at (13.55,.12) {$\mathcal{G}$};
  \node[conv, minimum width=1.2cm] (h1) at (16.7,2.4) {ReLU,\\Linear}; \node[conv, minimum width=1.2cm] (h2) at (16.7,.1) {ReLU,\\Linear, $\sigma$};
  \draw[flow] (g2p) -- (15.7,\ym) |- (h1.west); \draw[flow] (15.7,\ym) |- (h2.west);
  \draw[flow] (h1) -- ++(1.0,0) node[anchor=west, inner sep=1.5pt] {$\flow$, 2}; \draw[flow] (h2) -- ++(1.0,0) node[anchor=west, inner sep=1.5pt] {$\conf$, 2};
  \draw[flow] (15.7,\ym) -- (15.7,-.85) -- (4.85,-.85) -- (s1);
  \node[anchor=south, inner sep=2pt] at (10.25,-.85) {hidden state $\hid$, 384, for the next iteration};
\end{tikzpicture}%
}
\caption{\textbf{Network architecture.} (a)~Image encoder with 64 channels at one quarter of the image resolution. (b)~RepVGG block~\cite{ding2021repvgg}, whose branches are fused into a single convolution for deployment. (c)~Update operator with 384 channels. Only the correlation encoders $\phi_\lt$ and $\phi_\rt$ have separate weights for temporal (blue) and stereo edges (orange). IN, BN, LN: instance, batch, and layer normalization.}
\label{fig:architecture}
\end{figure*}

\Cref{fig:architecture} shows the layers of both networks.
The image encoder has the same output dimensions as the encoder of DPVO, so that the two can be exchanged without changing the update operator. Their sizes and runtimes are compared in \cref{sec:training}.
The network for the matching features applies instance normalization after the third and the sixth block, whereas the network for the context features does not use it.

The update operator has 3.64 million parameters, compared to 3.00 million for DPVO. The difference of 0.64 million is due to the epipolar correlation encoder $\phi_\rt$, which has the same layers as $\phi_\lt$. All other layers have the same dimensions as in DPVO and are initialized with its weights.
For the stereo edge, all correlation values outside the epipolar line are set to zero at the input of $\phi_\rt$, which leaves 126 of the 882 values.

\subsection{Calibration}
\label{app:calib}
\paragraph{KITTI.}
Previous work has shown that the accuracy of several methods on KITTI is limited by the released calibration~\cite{cvisic2021recalib}. We therefore recalibrate the cameras for sequences 00--10, following the procedure of~\cite{cvisic2021recalib}.
Based on the calibration recordings of KITTI, we estimate the intrinsics, the distortion, and the relative pose of the grayscale cameras by minimizing the reprojection error of the calibration board corners, while the left focal length, the principal point, and the baseline are fixed to the values of~\cite{cvisic2021recalib}.
For each recording day, we then adjust the tilt of the right camera such that the mean vertical offset between both images is zero on the sequences of that day.
Finally, we refine the horizontal and vertical focal length of the right camera (by about $+0.03\,\%$), one of its tangential distortion coefficients (1 to $2\cdot10^{-4}$), and the distortion near the image border.
For evaluation, the estimated poses are transformed from our rectified camera frame to that of KITTI using the constant rotation given by our calibration.
We will release the calibration files together with our code.
Our submission to the KITTI benchmark uses the calibration of~\cite{cvisic2021recalib} as published, a larger patch graph, and a higher input resolution. It averages the trajectories of nine runs, which together require 0.3\,s per frame on a desktop GPU.

\paragraph{M3ED.}
We refine the camera calibration using the calibration recordings of the dataset.

\subsection{Baselines}
\label{app:baselines}
\paragraph{KITTI.}
BASALT and the front end of DROID-SLAM use the released calibration. DROID-SLAM processes every image at a resolution of $800{\times}240$ pixels. MetricTrail downsamples and crops the images to $504{\times}280$ pixels and uses the released calibration, whereas we use the full image resolution and our own calibration.
\paragraph{M3ED.}
AirSLAM uses the calibration released with the dataset, and all other baselines use the same refined calibration as \sys. The front end of DROID-SLAM processes every second image, as does \sys, at a resolution of $512{\times}320$ pixels, and the poses between keyframes are interpolated after the sequence has been processed. ORB-SLAM3 and cuVSLAM process every image at the full resolution of $1280{\times}800$ pixels, and loop closing is disabled in ORB-SLAM3. When ORB-SLAM3 loses track, it starts a new map and saves only the largest one, which therefore covers only a part of some sequences. AirSLAM saves only the poses of its keyframes, on which it is evaluated. We report the median of three runs for DROID-SLAM, ORB-SLAM3, and cuVSLAM, and of five runs for AirSLAM. VINS-Fusion and BASALT were run once. For BASALT, the poses are associated with the ground truth with a larger time tolerance, which increases its ATE by 1 to 5\,\%.
\paragraph{EuRoC and TUM-VI.}
On EuRoC, BASALT uses the calibration and the configuration provided by its authors. On TUM-VI, DROID-SLAM uses the original images, rectified in the same way as for \sys and resized to $440{\times}440$ pixels. In V203 of EuRoC, many right images are missing, and some authors therefore exclude this sequence.
\paragraph{Sources of published results.}
Unless stated otherwise, results are taken from the original publications.
On KITTI, the results of ORB-SLAM2 and SOFT2 are taken from~\cite{cvisic2021recalib}, those of VINS-Fusion and ORB-SLAM3 from~\cite{lim2026twogo}, and those of OV2SLAM from~\cite{zeng2025biaselimpnp}.
On EuRoC, the results of MAC-VO are taken from~\cite{ning2026lesslearning}, those of SVO from~\cite{campos2021orbslam3}, and those of DROID-SLAM from~\cite{peng2024dvislam}.
On TUM-VI, the results of ORB-SLAM3, BASALT, and OKVIS2 are taken from~\cite{hilscher2026voca}.

\subsection{Training}
\label{app:training}
\paragraph{Training clips.}
Each clip consists of 16 stereo frames with a baseline of 0.25\,m. We use a window of 12 frames and a patch lifetime of 6.
The training procedure differs from inference in three aspects: we sample 24 patches per frame uniformly, optimize five poses, and keep edges to frames that have recently left the window, which are masked during inference.

\paragraph{Loss.}
With the estimated poses $\T$ and inverse depths $\idepth$ and the ground truth $\T^*$ and $\idepth^*$, the loss is
\begin{equation}
\mathcal{L} = \gamma_{\text{flow}}\,\mathcal{L}_{\text{flow}} + \gamma_{\text{pose}}\,\mathcal{L}_{\text{pose}}.
\end{equation}
The flow loss measures the distance between the patch reprojections obtained from the estimated state and from the ground truth,
\begin{equation}
\mathcal{L}_{\text{flow}}=\operatorname*{mean}_{e:\,|i-j|\le2}\;\min_{n\in 3\times3}\big\|\,\pat'_{e,n}(\T,\idepth)-\pat'_{e,n}(\T^*,\idepth^*)\,\big\| ,
\end{equation}
where $n$ denotes the pixels of the patch. It is evaluated for both cameras and for all points whose ground-truth projection lies inside the image. The pose loss penalizes the errors of all relative poses in the window. With $\T_{ij}=\T_j\T_i^{-1}$ and $(\Delta\R,\Delta\tr)=\T_{ij}\,\T_{ij}^{*-1}$, it is defined as
\begin{equation}
\mathcal{L}_{\text{pose}}=\operatorname*{mean}_{i,j}\left(\gamma_t\|\Delta\tr\| + \angle(\Delta\R)\right),
\end{equation}
where $\angle$ denotes the rotation angle and all $\gamma$ are constant weights.
The loss weights are $\gamma_{\text{flow}}=0.1$, $\gamma_{\text{pose}}=10$, and $\gamma_t=0.2$\,m$^{-1}$. The mean over all iterations, including 12 initialization iterations, is scaled by a factor of 18. Gradients are propagated to the image encoder for a random subset of 20\,\% of the edges.

\paragraph{Optimization.}
For stage~1, we use a schedule of 10,000 steps and select the weights at step 7,500. Stages 2, 3, and 4 are trained for 5,000, 6,000, and 5,000 steps, respectively.
In stage~3, we use a batch size of 32, a peak learning rate of $2{\cdot}10^{-3}$, and the relative squared error of the matching and context features as distillation loss.
All stages with BA use a batch size of one and AdamW with a one-cycle learning rate schedule. The peak learning rate is $10^{-5}$ for the update operator and $10^{-4}$ for newly added layers. For the image encoder, it is $10^{-5}$ in stage~1 and $5{\cdot}10^{-5}$ in stage~4.
The gradient norms of the update operator and the image encoder are clipped separately at 10. We use an exponential moving average of the weights with a decay of 0.999.

\paragraph{Data augmentation.}
We use crops of $640{\times}480$ pixels at scales of 1, 0.8, and 0.6. Consecutive frames are selected such that their mean optical flow is close to a target value sampled between 5 and 75 pixels for each clip.
Half of the clips are converted to grayscale. Color jitter and intensity inversion are applied identically to both cameras, together with a small random gain per camera.

\section{Additional Results}
\label{app:sequences}

We report the rotation errors on KITTI in \cref{tab:kitti_rot}, the results per sequence on EuRoC and TUM-VI in \cref{tab:euroc,tab:tumvi}, and detailed results on M3ED in \cref{tab:m3ed_detail}.

\begin{table*}[!tp]
\centering
\caption{\textbf{Rotation error on KITTI 00--10.} The last column shows the translation error averaged over all segments.}
\label{tab:kitti_rot}
\fitbox{\textwidth}{\small{\footnotesize\setlength{\tabcolsep}{3.0pt}%
\begin{tabular}{@{}c@{}}
\begin{tabular*}{7in}{@{}l@{\hspace{4pt}\extracolsep{\fill}}rrrrrrrrrrr@{\hspace{8pt}}rrr@{\hspace{8pt}}r@{}}
\toprule
& \multicolumn{14}{c}{Rotation error $r_\mathrm{rel}$ ($^\circ$/100\,m)} & $t_\mathrm{rel}$ (\%) \\ \cmidrule(lr){2-15}\cmidrule(l){16-16} Method & 00 & 01 & 02 & 03 & 04 & 05 & 06 & 07 & 08 & 09 & 10 & \shortstack{\strut Mean\\\strut (11)} & \shortstack{\strut w/o 03\\\strut (10)} & \shortstack{\strut All seg.\\\strut (10)} & \shortstack{\strut All seg.\\\strut (10)} \\
\midrule
Stereo DSO\,\cite{wang2017stereodso} & 0.26 & 0.09 & 0.21 & \second{0.16} & 0.15 & 0.19 & 0.20 & 0.36 & 0.25 & 0.18 & 0.18 & \second{0.20} & 0.21 & -- & -- \\
ORB-SLAM2, recal.\,\cite{murartal2017orbslam2} & 0.17 & 0.21 & 0.16 & -- & 0.22 & \second{0.13} & \best{0.11} & 0.20 & 0.17 & 0.15 & 0.23 & -- & 0.17 & 0.16 & 0.65 \\
SOFT2\,\cite{cvisic2023soft2} & 0.28 & 0.16 & 0.21 & -- & 0.07 & 0.24 & 0.23 & 0.33 & 0.28 & 0.18 & 0.24 & -- & 0.22 & 0.24 & 0.76 \\
SOFT2, recal.\,\cite{cvisic2023soft2} & \second{0.16} & \best{0.08} & \best{0.11} & -- & \best{0.05} & \best{0.11} & 0.12 & \second{0.16} & \second{0.16} & \best{0.08} & \best{0.14} & -- & \best{0.12} & \best{0.13} & \second{0.55} \\
BASALT\,\cite{usenko2020basalt}$^\dagger$ & 0.26 & 0.30 & 0.27 & 0.23 & 0.14 & 0.24 & 0.24 & 0.72 & 0.30 & 0.17 & 0.31 & 0.29 & 0.30 & 0.27 & 1.21 \\
DROID-SLAM\,\cite{teed2021droid}$^\dagger$ & 0.34 & 0.16 & 0.32 & 0.27 & 0.31 & 0.31 & 0.22 & \fail & 0.33 & 0.24 & 0.28 & \fail & \fail & \fail & \fail \\
\textbf{Ours, released calibration} & 0.27 & 0.13 & 0.26 & 0.19 & 0.22 & 0.25 & 0.20 & 0.49 & 0.31 & 0.23 & 0.25 & 0.25 & 0.26 & 0.26 & 0.89 \\
\textbf{Ours} & \best{0.15} & \best{0.08} & \best{0.11} & \best{0.12} & \second{0.06} & \second{0.13} & \best{0.11} & \best{0.15} & \best{0.15} & \second{0.09} & \best{0.14} & \best{0.12} & \best{0.12} & \best{0.13} & \best{0.51} \\
\bottomrule
\end{tabular*}\\
\noalign{\vskip 3pt}\parbox[t]{7in}{\scriptsize\raggedright All segments: average over all segments without sequence 03. Recal.: calibration refined by the authors of\,\cite{cvisic2021recalib}.\strut}
\end{tabular}}%
}
\end{table*}

\begin{table*}[!tp]
\centering
\caption{\textbf{Stereo odometry on EuRoC.} ATE in m per sequence.}
\label{tab:euroc}
\fitbox{\textwidth}{\small{\footnotesize\setlength{\tabcolsep}{4.4pt}%
\begin{tabular}{@{}c@{}}
\begin{tabular*}{7in}{@{}l@{\hspace{4pt}\extracolsep{\fill}}rrrrrrrrrrr@{\hspace{8pt}}rr@{}}
\toprule
Method & MH01 & MH02 & MH03 & MH04 & MH05 & V101 & V102 & V103 & V201 & V202 & V203 & \shortstack{\strut Mean\\\strut (11)} & \shortstack{\strut w/o V203\\\strut (10)} \\
\midrule
\multicolumn{14}{@{}l}{\emph{$\SE$ alignment}} \\
VINS-Fusion\,\cite{qin2019vinsfusion} & 0.54 & 0.46 & 0.33 & 0.78 & 0.50 & 0.55 & 0.23 & \fail & 0.23 & 0.20 & \fail & \fail & \fail \\
MAC-VO\,\cite{qiu2025macvo} & 0.57 & 0.54 & 2.5 & 1.97 & 1.52 & 0.46 & 0.94 & 1.05 & 0.38 & 0.9 & 1.29 & 1.10 & 1.083 \\
SVO\,\cite{forster2017svo} & \second{0.040} & 0.070 & 0.270 & \second{0.170} & \second{0.120} & \best{0.040} & \best{0.040} & 0.070 & 0.050 & 0.090 & 0.790 & 0.159 & 0.096 \\
BASALT\,\cite{usenko2020basalt}$^\dagger$ & 0.076 & 0.067 & 0.116 & 0.177 & 0.153 & 0.055 & 0.123 & 1.963 & 0.069 & 1.367 & \fail & \fail & 0.417 \\
DROID-SLAM\,\cite{teed2021droid} & 0.065 & 0.042 & \second{0.098} & 0.191 & 0.133 & 0.063 & 0.045 & \second{0.043} & \best{0.040} & \second{0.054} & \second{0.101} & \second{0.080} & \second{0.077} \\
DVI-SLAM\,\cite{peng2024dvislam} & 0.043 & \second{0.041} & \best{0.064} & \best{0.148} & \best{0.114} & 0.063 & \best{0.040} & \best{0.031} & \second{0.049} & \best{0.050} & \best{0.080} & \best{0.066} & \best{0.064} \\
\textbf{Ours} & \best{0.036} & \best{0.038} & 0.152 & 0.172 & 0.138 & \second{0.050} & 0.067 & 0.049 & 0.058 & 0.074 & 0.116 & 0.086 & 0.083 \\
\midrule
\multicolumn{14}{@{}l}{\emph{$\Sim$ alignment}} \\
cuVSLAM\,\cite{korovko2025cuvslam} & -- & -- & -- & -- & -- & -- & -- & -- & -- & -- & -- & -- & 0.13 \\
\textbf{Ours} & 0.036 & 0.031 & 0.152 & 0.170 & 0.138 & 0.046 & 0.067 & 0.045 & 0.058 & 0.074 & 0.116 & 0.085 & \best{0.082} \\
\bottomrule
\end{tabular*}
\end{tabular}}%
}
\end{table*}

\begin{table}[!tp]
\centering
\caption{\textbf{Stereo odometry on the TUM-VI rooms.} The two blocks use different input images.}
\label{tab:tumvi}
\fitbox{\columnwidth}{\small{\footnotesize\setlength{\tabcolsep}{2.3pt}%
\begin{tabular}{@{}c@{}}
\begin{tabular*}{3.35in}{@{}l@{\hspace{4pt}\extracolsep{\fill}}rrrrrr@{\hspace{5pt}}r@{}}
\toprule
Method & 1 & 2 & 3 & 4 & 5 & 6 & Mean \\
\midrule
\multicolumn{8}{@{}l}{\emph{Original images}} \\
DROID-SLAM\,\cite{teed2021droid}$^\dagger$ & 0.129 & 0.181 & \best{0.111} & 0.056 & 0.070 & 0.047 & 0.099 \\
\textbf{Ours} & \best{0.061} & \best{0.097} & 0.121 & \best{0.029} & \best{0.057} & \best{0.036} & \best{0.067} \\
\midrule
\multicolumn{8}{@{}l}{\emph{Video compressed to 500\,kbit/s, run by the authors of VOCA}} \\
ORB-SLAM3\,\cite{campos2021orbslam3} & 0.077 & \best{0.076} & \best{0.123} & \second{0.081} & \second{0.078} & 0.078 & \best{0.086} \\
VOCA\,\cite{hilscher2026voca} & \second{0.068} & 0.127 & 0.159 & \best{0.071} & \best{0.077} & \second{0.048} & \second{0.092} \\
BASALT\,\cite{usenko2020basalt} & \best{0.063} & 0.128 & \second{0.153} & 0.144 & 0.545 & \best{0.047} & 0.180 \\
OKVIS2\,\cite{leutenegger2022okvis2} & \fail & \second{0.12} & 0.213 & 0.087 & 0.548 & 0.058 & \fail \\
\bottomrule
\end{tabular*}\\
\noalign{\vskip 3pt}\parbox[t]{3.35in}{\scriptsize\raggedright ATE in m after $\SE$ alignment.\strut}
\end{tabular}}%
}
\end{table}

\begin{table*}[!tp]
\centering
\caption{\textbf{Detailed results on M3ED.} Variation between runs, scale error, and relative pose error (RPE).}
\label{tab:m3ed_detail}
\fitbox{\textwidth}{\small{\footnotesize\setlength{\tabcolsep}{4.5pt}%
\begin{tabular}{@{}c@{}}
\begin{tabular*}{7in}{@{}l@{\hspace{4pt}\extracolsep{\fill}}rrrrrr@{\hspace{16pt}}rrrrrr@{}}
\toprule
& \multicolumn{6}{c}{\textbf{Ours}} & \multicolumn{6}{c}{DROID-SLAM$^\dagger$} \\ \cmidrule(lr){2-7}\cmidrule(l){8-13} Sequence & Median & Lowest & Highest & \shortstack{\strut Scale\\\strut (\%)} & \shortstack{\strut RPE\\\strut (cm)} & \shortstack{\strut RPE\\\strut ($^\circ$)} & Median & Lowest & Highest & \shortstack{\strut Scale\\\strut (\%)} & \shortstack{\strut RPE\\\strut (cm)} & \shortstack{\strut RPE\\\strut ($^\circ$)} \\
\midrule
building loop & 0.100 & 0.083 & 0.125 & 0.13 & 1.73 & 0.52 & 0.114 & 0.114 & 0.114 & 0.08 & 1.66 & 0.52 \\
obstacles & 0.102 & 0.090 & 0.123 & 0.47 & 3.22 & 0.90 & 0.291 & 0.263 & 0.544 & 0.16 & 6.46 & 1.50 \\
stairs & 0.041 & 0.037 & 0.060 & 0.43 & 1.85 & 0.64 & 0.099 & 0.099 & 0.099 & 2.43 & 2.13 & 0.59 \\
stairwell & 0.267 & 0.262 & 0.270 & 4.01 & 6.07 & 1.83 & 0.258 & 0.257 & 0.258 & 3.16 & 5.26 & 0.94 \\
forest easy 1 & 0.050 & 0.046 & 0.058 & 0.37 & 2.68 & 0.80 & 0.106 & 0.106 & 0.106 & 1.39 & 2.73 & 0.79 \\
forest easy 2 & 0.056 & 0.049 & 0.056 & 0.42 & 2.58 & 0.79 & 0.274 & 0.274 & 0.274 & 3.85 & 3.34 & 0.78 \\
forest hard & 0.096 & 0.092 & 0.119 & 0.56 & 3.66 & 0.99 & 0.076 & 0.076 & 0.076 & 0.36 & 2.85 & 0.83 \\
forest road 1 & 0.288 & 0.261 & 0.291 & 0.02 & 2.23 & 0.52 & 0.446 & 0.446 & 0.446 & 0.34 & 2.23 & 0.52 \\
day art plaza loop & 0.297 & 0.287 & 0.318 & 0.14 & 2.91 & 0.58 & 0.291 & 0.291 & 0.291 & 0.69 & 3.20 & 0.56 \\
day penno short loop & 0.323 & 0.302 & 0.345 & 0.10 & 2.79 & 0.59 & 0.680 & 0.680 & 0.680 & 2.76 & 4.82 & 0.60 \\
day rocky steps & 0.208 & 0.155 & 0.241 & 0.82 & 3.09 & 0.46 & 0.706 & 0.705 & 0.706 & 3.04 & 3.41 & 0.46 \\
day skatepark 1 & 0.055 & 0.052 & 0.062 & 0.14 & 3.61 & 0.56 & 0.110 & 0.109 & 0.112 & 1.78 & 5.52 & 0.54 \\
day skatepark 2 & 0.058 & 0.049 & 0.063 & 0.24 & 5.76 & 0.65 & 1.771 & 1.761 & 1.890 & 18.13 & 37.42 & 1.21 \\
day srt green loop & 0.128 & 0.125 & 0.144 & 0.59 & 2.71 & 0.56 & 0.152 & 0.152 & 0.152 & 0.67 & 2.70 & 0.54 \\
night penno plaza lights & 0.110 & 0.106 & 0.124 & 0.12 & 5.35 & 0.65 & 0.353 & 0.353 & 0.353 & 3.35 & 4.96 & 0.64 \\
night penno short loop & 0.484 & 0.468 & 0.550 & 0.91 & 4.71 & 0.58 & 0.457 & 0.457 & 0.457 & 1.63 & 3.66 & 0.56 \\
\midrule
Mean over 16 sequences & 0.166 & 0.154 & 0.184 & 0.59 & 3.43 & 0.73 & 0.386 & 0.384 & 0.410 & 2.74 & 5.77 & 0.72 \\
\bottomrule
\end{tabular*}\\
\noalign{\vskip 3pt}\parbox[t]{7in}{\scriptsize\raggedright ATE in m after $\SE$ alignment: median, lowest, and highest of three runs. Scale: scale error. RPE over intervals of 1\,s.\strut}
\end{tabular}}%
}
\end{table*}

\section{Runtime and Graph Size}
\label{app:graphsize}

\begin{table}[!tp]
\centering
\caption{\textbf{Runtime per frame on a Jetson AGX Orin.} We use the same configuration as in the accuracy evaluation.}
\label{tab:runtime}
\fitbox{\columnwidth}{\small{\footnotesize\setlength{\tabcolsep}{3pt}%
\begin{tabular}{@{}c@{}}
\begin{tabular*}{3.35in}{@{}l@{\hspace{4pt}\extracolsep{\fill}}rrrrr@{}}
\toprule
Dataset & \shortstack{\strut Mean\\\strut (ms)} & \shortstack{\strut 95th pct.\\\strut (ms)} & fps & \shortstack{\strut Memory\\\strut (GB)} & \shortstack{\strut Power\\\strut (W)} \\
\midrule
M3ED & 24.3 & 25.1 & 41.2 & 0.7 & 40 \\
EuRoC & 24.7 & 25.5 & 40.5 & 0.8 & 42 \\
TUM-VI & 23.3 & 25.0 & 42.9 & 0.7 & 41 \\
KITTI & 39.4 & 40.5 & 25.4 & 1.2 & 42 \\
\midrule
Component & Encoder & Correl. & Operator & BA & \\ \midrule
M3ED (ms) & 3.4 & 5.6 & 10.5 & 2.5 &  \\
\bottomrule
\end{tabular*}\\
\noalign{\vskip 3pt}\parbox[t]{3.35in}{\scriptsize\raggedright Memory: GPU memory. Power: Orin module. Components: mean time per frame.\strut}
\end{tabular}}%
}
\end{table}

\Cref{tab:runtime} reports the runtime for each dataset and that of the individual components on M3ED. Since the number of iterations can vary between frames, we report the 95th percentile in addition to the mean. On M3ED, 99.9\,\% of the frames require only a single iteration.
The update operator accounts for 10.5\,ms, the correlation for 5.6\,ms, the image encoder including the patch extraction for 3.4\,ms, and the BA for 2.5\,ms. The remaining time is mainly spent on the keyframe selection and the rectification of the images.

\begin{figure}[!tp]
\centering
\includegraphics[width=\columnwidth]{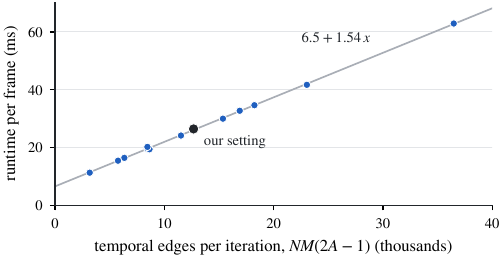}
\caption{\textbf{Mean runtime per frame as a function of the graph size} on an AGX Orin, measured with an extended version of \sys that includes loop closing. Only temporal edges are counted.}
\label{fig:scaling}
\end{figure}

\Cref{fig:scaling} shows the runtimes of 13 configurations with 24 to 128 patches, windows of 12 to 20 frames, and patch lifetimes of 6 to 10 on an indoor sequence of M3ED. They are well approximated by a linear model with a constant term of 6.5\,ms and 1.54\,ms per thousand temporal edges, with a maximum error of 0.7\,ms.
\end{document}